\PassOptionsToPackage{unicode}{hyperref}
\PassOptionsToPackage{hyphens}{url}
\PassOptionsToPackage{dvipsnames,svgnames,x11names}{xcolor}
\documentclass[
  12pt]{article}

\usepackage{amsmath,amssymb}
\usepackage{iftex}
\ifPDFTeX
  \usepackage[T1]{fontenc}
  \usepackage[utf8]{inputenc}
  \usepackage{textcomp} 
\else 
  \usepackage{unicode-math}
  \defaultfontfeatures{Scale=MatchLowercase}
  \defaultfontfeatures[\rmfamily]{Ligatures=TeX,Scale=1}
\fi
\usepackage{lmodern}
\usepackage{booktabs}
\usepackage{adjustbox}
\ifPDFTeX\else  
\fi
\IfFileExists{upquote.sty}{\usepackage{upquote}}{}
\IfFileExists{microtype.sty}{
  \usepackage[]{microtype}
  \UseMicrotypeSet[protrusion]{basicmath} 
}{}
\makeatletter
\@ifundefined{KOMAClassName}{
  \IfFileExists{parskip.sty}{%
    \usepackage{parskip}
  }{
    \setlength{\parindent}{0pt}
    \setlength{\parskip}{6pt plus 2pt minus 1pt}}
}{
  \KOMAoptions{parskip=half}}
\makeatother
\usepackage{xcolor}
\usepackage{algorithm}
\usepackage{algpseudocode}
\makeatletter
\ifx\paragraph\undefined\else
  \let\oldparagraph\paragraph
  \renewcommand{\paragraph}{
    \@ifstar
      \xxxParagraphStar
      \xxxParagraphNoStar
  }
  \newcommand{\xxxParagraphStar}[1]{\oldparagraph*{#1}\mbox{}}
  \newcommand{\xxxParagraphNoStar}[1]{\oldparagraph{#1}\mbox{}}
\fi
\ifx\subparagraph\undefined\else
  \let\oldsubparagraph\subparagraph
  \renewcommand{\subparagraph}{
    \@ifstar
      \xxxSubParagraphStar
      \xxxSubParagraphNoStar
  }
  \newcommand{\xxxSubParagraphStar}[1]{\oldsubparagraph*{#1}\mbox{}}
  \newcommand{\xxxSubParagraphNoStar}[1]{\oldsubparagraph{#1}\mbox{}}
\fi
\makeatother

\usepackage{longtable,booktabs,array}
\usepackage{calc} 
\usepackage{etoolbox}
\makeatletter
\patchcmd\longtable{\par}{\if@noskipsec\mbox{}\fi\par}{}{}
\makeatother
\IfFileExists{footnotehyper.sty}{\usepackage{footnotehyper}}{\usepackage{footnote}}
\makesavenoteenv{longtable}
\usepackage{graphicx}
\makeatletter
\def\maxwidth{\ifdim\Gin@nat@width>\linewidth\linewidth\else\Gin@nat@width\fi}
\def\maxheight{\ifdim\Gin@nat@height>\textheight\textheight\else\Gin@nat@height\fi}
\makeatother
\setkeys{Gin}{width=\maxwidth,height=\maxheight,keepaspectratio}
\makeatletter
\def\fps@figure{htbp}
\makeatother

\makeatletter
\@ifpackageloaded{caption}{}{\usepackage{caption}}
\AtBeginDocument{%
\ifdefined\contentsname
  \renewcommand*\contentsname{Table of contents}
\else
  \newcommand\contentsname{Table of contents}
\fi
\ifdefined\listfigurename
  \renewcommand*\listfigurename{List of Figures}
\else
  \newcommand\listfigurename{List of Figures}
\fi
\ifdefined\listtablename
  \renewcommand*\listtablename{List of Tables}
\else
  \newcommand\listtablename{List of Tables}
\fi
\ifdefined\figurename
  \renewcommand*\figurename{Figure}
\else
  \newcommand\figurename{Figure}
\fi
\ifdefined\tablename
  \renewcommand*\tablename{Table}
\else
  \newcommand\tablename{Table}
\fi
}
\@ifpackageloaded{float}{}{\usepackage{float}}
\floatstyle{ruled}
\@ifundefined{c@chapter}{\newfloat{codelisting}{h}{lop}}{\newfloat{codelisting}{h}{lop}[chapter]}
\floatname{codelisting}{Listing}

\makeatother
\makeatletter
\@ifpackageloaded{caption}{}{\usepackage{caption}}
\@ifpackageloaded{subcaption}{}{\usepackage{subcaption}}
\makeatother

\newtheorem{assumption}{Assumption}
\newtheorem{theorem}{Theorem}

\newtheorem{remark}{Remark}
\newtheorem{corollary}{Corollary}

\ifLuaTeX
  \usepackage{selnolig}  
\fi
\usepackage[]{natbib}
\usepackage{bookmark}

\IfFileExists{xurl.sty}{\usepackage{xurl}}{} 
\hypersetup{
  pdftitle={Title},
  pdfauthor={Author 1; Author 2},
  pdfkeywords={3 to 6 keywords, that do not appear in the title},
  colorlinks=true,
  linkcolor={blue},
  filecolor={Maroon},
  citecolor={Blue},
  urlcolor={Blue},
  pdfcreator={LaTeX via pandoc}}

\newcommand{\anon}{1}

\begin{document}

\def\spacingset#1{\renewcommand{\baselinestretch}%
{#1}\small\normalsize} \spacingset{1}


\if1\anon
{
  \title{\bf Optimal Transfer Learning for Human Preference Scores from Heterogeneous Machine Judges with Application to LLM Rankings}
    \author{Caixing Wang$^1$, Fan Zhou$^{2}$, Chao Ying$^1$  \vspace{0.2em} \\ 
    $^1$ \textit{School of Statistics and Data Science, Southeast University}\\
    $^2$ \textit{School of Statistics and Data Science \& Institute of Big Data Research,\kern-1.5pt}\\
    \textit{Shanghai University of Finance and Economics}}
     \date{}
  \maketitle
} \fi

\if0\anon
{
  \bigskip
  \bigskip
  \bigskip
  \begin{center}
    {\LARGE\bf Optimal Transfer Learning for Human Preference Scores from Heterogeneous Machine Judges with Application to LLM Rankings}
\end{center}
  \medskip
} \fi

\bigskip
\begin{abstract}
Human pairwise comparisons are central to the reliable
evaluation and ranking of candidate systems,
such as large language models (LLMs), but are costly to collect at scale. Machine judges, including LLM evaluators and reward models, provide abundant auxiliary comparisons. However, their preferences often differ from human preferences and from one another. We propose an adaptive preference transfer estimator (APTE) under the Bradley--Terry model. APTE exploits a common low-dimensional preference space shared across heterogeneous machine judges to improve human preference estimation. Specifically, we first construct a low-rank pilot estimator of the machine preference matrix and apply a one-step Fisher correction to improve the estimation of the common preference space. We then estimate human preference scores within the learned space and adaptively combine the resulting estimator with a human-only estimator through exponential aggregation. We establish the non-asymptotic risk bounds for APTE that characterize the benefit of transfer in terms of the preference discrepancy and the machine signal strength along human preference directions. We further provide a matching minimax lower bound and show that APTE achieves the optimal rate under suitable conditions without prior
knowledge of these two quantities. Moreover, we identify conditions under which the one-step
Fisher correction strictly improves the final human
estimation risk under an equal machine comparison budget. Simulation studies support our theoretical findings, and an application to LLM ranking demonstrates the benefits of machine comparisons in improving human preference prediction and ranking stability.
\end{abstract}

\noindent%
\vfill

\newpage
\spacingset{1.8} 

\section{Introduction}

Human preference comparisons are widely used to  evaluate and rank competing systems, ranging from sports teams and consumer products to large language models (LLMs) \citep{zheng2023judging,chiang2024chatbot}. For instance, Chatbot Arena presents users with responses
generated by two candidate LLMs and asks them to select the preferred response. The resulting pairwise comparisons are then used to estimate preference scores and rank the candidate models. Accurately estimating human preference scores from human comparisons alone requires a prohibitive sample size. However, collecting sufficient human comparisons is costly and time-consuming, particularly as the number of candidate models increases.

To ease this bottleneck, practitioners increasingly use machine judges, including LLM-based evaluators
\citep{dubois2024length,sun2026dsarena} and reward models
\citep{lambert2025rewardbench}, to obtain comparisons
at scale and at low cost. Yet machine judges are imperfect proxies for human users. For instance, LLM judges may favour responses based on their position \citep{wang2024large}, length \citep{dubois2024length}, or whether they are generated by the judges themselves \citep{panickssery2024llm}. Moreover, the agreement between machine and human judgements varies substantially across machine judges
and evaluation tasks \citep{bavaresco2025llms}.
A central statistical question is therefore how to
effectively exploit comparisons from heterogeneous
machine judges to improve human preference estimation
despite such preference discrepancies.

In this paper, we focus on the problem of estimating
human preference scores using limited human comparisons and abundant comparisons from heterogeneous machine judges. Rather than assuming that individual machine judges have preferences similar to those of humans, we consider a setting in which machine judges share a common low-dimensional preference space, while human preferences need not belong to this space. This setting is motivated by recent empirical studies showing that human and machine preferences reflect multiple evaluation criteria, such as correctness, coherence and clarity, but different judges may attach different importance to these criteria \citep{liu2023geval,li2024dissecting}.
Even when individual machine preferences differ
substantially from human preferences, their common
preference space may still contain useful information
about human preferences.

This paper aims to address several fundamental
statistical questions arising from this problem.
First, what is the statistical limit of human preference estimation in the presence of heterogeneous machine comparisons? How does this limit depend on the discrepancy between human and machine preferences and the strength of machine signals along human preference directions?
Second, can we construct an estimator that achieves
the optimal rate without prior knowledge of the
usefulness of machine comparisons? Third, how can we improve the estimation of the machine preference space, and under what conditions does such an improvement translate into more accurate
human preference estimation?

To address these questions, we model human and machine
pairwise comparisons using the Bradley--Terry model
\citep{bradley1952rank} and assume that the machine
preference matrix has a low-rank structure. Under this framework, we propose an adaptive preference transfer estimator (APTE), which consists of three main stages. In the first stage, we
construct a low-rank pilot estimator of the machine
preference matrix and apply a one-step Fisher correction to reduce its estimation bias. We then learn the common preference space from the corrected matrix using the left singular vectors of the pilot estimator. In the second stage, we estimate human preference scores within the learned space, thereby reducing the dimension of the estimation problem. Since the learned preference space may not provide a good approximation to human preferences, we finally combine the transferred estimator with a human-only estimator through exponential aggregation. The weights of the aggregation  are determined by their predictive performance in independent human comparisons.

Our theoretical analysis reveals that the benefit of
transfer is governed by two quantities: the discrepancy
between human preferences and the machine preference
space, and the machine signal strength along directions
relevant to human preferences. Specifically, let
$S_0=UDV^\top$ denote the machine preference matrix
of rank $d$, and let $s_0^\star=Vb$ be the best bounded
approximation to the human preference vector $\theta_0$
within the machine preference space. We characterize
these two quantities by
\[
    \epsilon^2=\frac{1}{M}
    \|\theta_0-s_0^\star\|_2^2,
    \qquad
    \omega_0=M\sum_{j=1}^d\frac{b_j^2}{\sigma_j^2},
\]
where $\sigma_j$ is the $j$th nonzero singular value
of $S_0$. With $M$ candidate systems, $n$ human
comparisons and $N$ machine comparisons, we establish,
under suitable conditions, the risk bound
\[
    \frac{1}{M}\mathbb E
    \|\widehat\theta_{\mathrm{APTE}}-\theta_0\|_2^2
    \lesssim
    \min\left\{
        \frac{M}{n},
        \frac{d}{n}+\epsilon^2+\frac{\omega_0M}{N}
    \right\}.
\]
This bound characterizes the trade-off between the
reduction in estimation error achieved by transfer
and the additional errors arising from preference
discrepancy and learning the machine preference space.
In particular, even when human preferences belong
to the machine preference space, the benefit of
transfer depends on how accurately the relevant
preference directions can be learned from machine
comparisons. 

\begin{figure}[t]
    \centering
    \includegraphics[width=\textwidth]{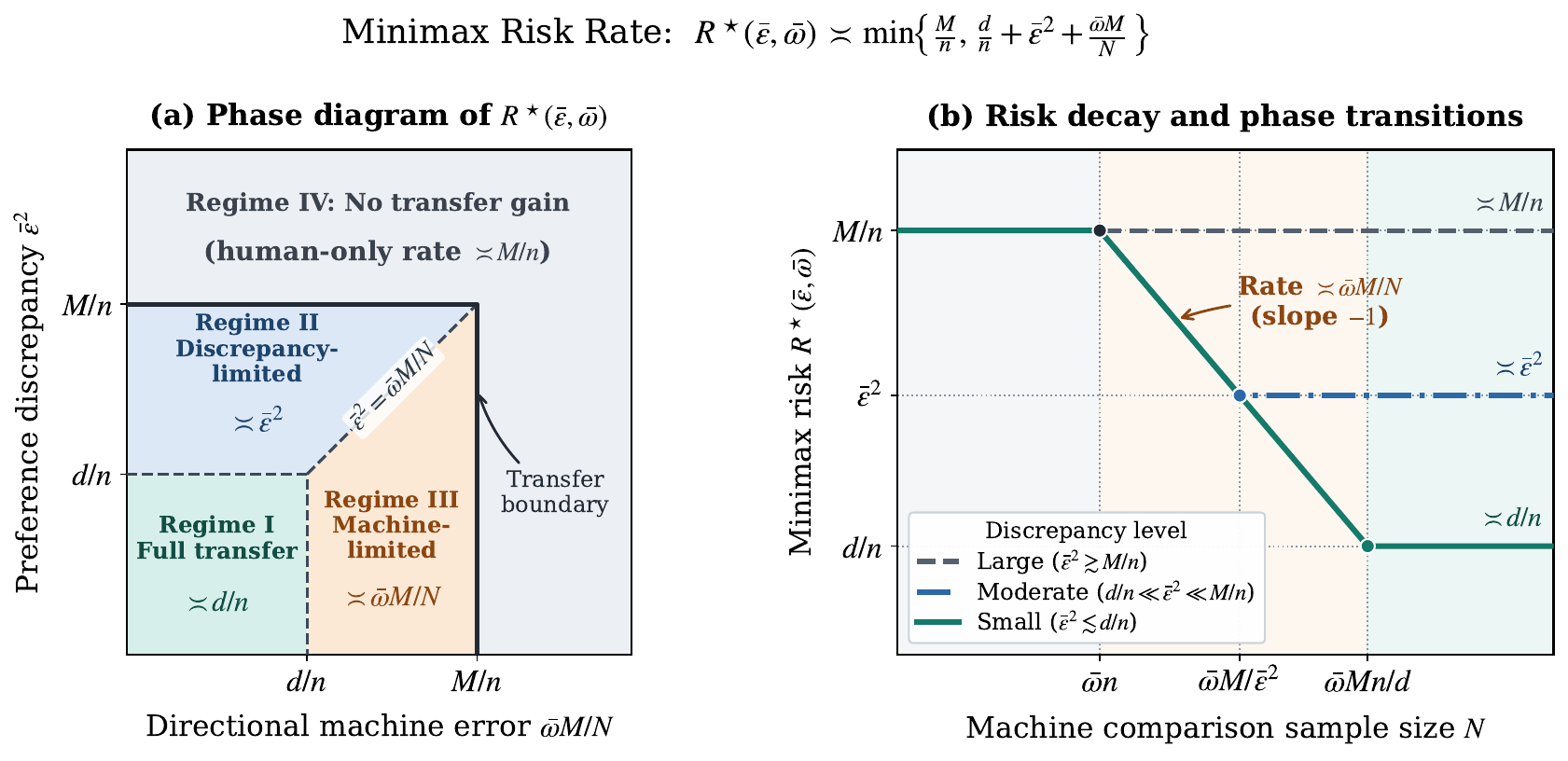}
    \caption{Phase diagram and transitions of the minimax rate, where $\bar\epsilon^2$ and $\bar\omega$ are upper bounds on
$\epsilon^2$ and $\omega_0$, respectively.}
    \label{fig:phase}
\end{figure}

We further establish a matching minimax lower
bound over parameter spaces indexed by upper bounds
on $\epsilon^2$ and $\omega_0$, showing that APTE
adaptively achieves the optimal rate without prior
knowledge of these quantities. Figure~\ref{fig:phase} illustrates the four regimes of
the minimax rate and the corresponding phase transitions
as the number of machine comparisons increases.
APTE always achieves at least the human-only rate
$M/n$, and can attain the low-dimensional oracle rate
$d/n$ when the preference discrepancy is sufficiently
small and the machine comparisons are sufficiently
informative.

An additional contribution of this paper is to
characterize the role of Fisher correction in
transfer learning. By eliminating the first-order
conditional bias of the pilot estimator, Fisher
correction yields a sharper directional approximation
error bound. We further establish conditions under
which Fisher correction strictly reduces the risk
of human preference estimation with the same number
of machine comparisons. We conduct extensive simulation studies to examine the effects of human sample size, preference discrepancy, machine judge heterogeneity and directional signal strength,
as well as the benefit of Fisher correction.
We further apply APTE to the ranking of 17 LLMs using
human and machine comparisons from Preference Proxy
Evaluations \citep{frick2025evaluate}.
The results demonstrate that incorporating heterogeneous machine comparisons can improve human preference prediction and ranking stability, particularly when human comparisons are limited.

\subsection{Related work}

\noindent\textbf{Statistical ranking and low-rank preference learning.} Statistical estimation from pairwise comparisons has been extensively studied under the Bradley--Terry model, with particular attention to minimax estimation rates, comparison
graph topology and ranking accuracy \citep{shah2016estimation,chen2019spectral,hendrickx2020minimax}. For multiple judges or tasks,  \citet{li2026llm} and \citet{li2026low} study low-rank structures for preference estimation and inference from
sparse pairwise comparisons. While these studies focus on estimating preferences across observed tasks, our objective is to transfer the preference structure learned from machine judges to a human target with limited comparisons.

\noindent\textbf{Statistical transfer learning.}
Statistical transfer learning aims to improve estimation and prediction in a target problem by borrowing information from related source datasets. Recent developments include high-dimensional linear regression \citep{li2022transfer}, generalized linear models \citep{tian2023transfer} and nonparametric methods \citep{reeve2021adaptive,wang2023transfer}.
An important issue in this literature is how to identify informative sources and avoid negative transfer. For pairwise comparison data, \citet{hermes2024multi} developed a transfer learning method that improves preference
estimation for a primary attribute by incorporating
comparisons from related secondary attributes.
While these methods typically exploit similarities between individual source and target parameters, our approach transfers a common preference space learned from multiple sources. We don't require individual machine preferences to be close to human preferences.

\noindent\textbf{Representation learning.}
Our work is closely related to representation learning, which exploits shared structures across multiple tasks to reduce the sample complexity of learning new tasks. \citet{tripuraneni2021provable} and \citet{du2021few} established theoretical guarantees for transferring low-dimensional representations learned from multiple
source tasks. \citet{chen2022active} and \citet{wang2023improved} investigated how target--source relevance can guide sample
allocation across source tasks, while \citet{chen2024power} extended this idea to learning from pairwise preference feedback.
\citet{tian2025learning} studied learning from similar
but nonidentical linear representations and established adaptive and minimax guarantees. Our work studies preference transfer from sparse pairwise
comparisons, where individual machine judges may have
insufficient observations for separate preference estimation. We allow human preferences to lie outside the shared machine preference space and characterize the estimation risk through both preference discrepancy and directional machine signal
strength.

\noindent\textbf{LLM evaluation.}
The evaluation of LLMs has received considerable attention, with recent studies investigating human preference-based ranking \citep{chiang2024chatbot,ameli2025statistical},
LLM-based evaluators \citep{zheng2023judging} and reward models \citep{frick2025evaluate}.
From a statistical perspective, \citet{chatzi2024prediction} combined human and machine comparisons to construct confidence sets for LLM rankings, while
\citet{sargent2026prediction} developed prediction-powered ranking methods under adaptive sampling.
\citet{cai2026dial} studied shared preference structures across LLM judges for adaptive human preference calibration and statistical inference under fixed-dimensional asymptotics. In contrast, we characterize the non-asymptotic statistical limits of preference transfer in growing dimensions and establish adaptive minimax optimality.

\noindent\textbf{Notation.}
For a positive integer $m$, let $[m]=\{1,\ldots,m\}$.
For a vector $v$, let $\|v\|_2$ denote its Euclidean norm.
For a matrix $A$, let $\|A\|_{\mathrm{op}}$ and
$\|A\|_{\max}$ denote its operator and entrywise maximum
norms, respectively, and let $\sigma_j(A)$ and
$\sigma_{\min}(A)$ denote its $j$th largest and smallest
singular values, respectively.
We write $A_{i\cdot}$ for the $i$th row of $A$.
Let $I_m$ denote the $m\times m$ identity matrix and
$\mathbf{1}$ the all-ones vector.
We write $A\preceq B$ if $B-A$ is positive semidefinite.
For nonnegative quantities $a$ and $b$, we write
$a\lesssim b$ if $a\leq Cb$ for some constant $C>0$,
$a\gtrsim b$ if $b\lesssim a$, and $a\asymp b$ if both hold.
Throughout, $C$ and $c$ denote generic positive constants
that may vary from line to line.
Expectations are taken over all relevant random variables
unless specified by subscripts or conditioning.

\section{Problem Setup}

In this section, we introduce the human and machine preference models, describe the pairwise comparison data, and formulate our statistical objective.

\subsection{Human and machine preference scores}

We consider the problem of estimating human preference scores for $M$ candidate systems from pairwise comparisons. An example is the evaluation of large language models (LLMs), where human judges compare responses generated by pairs of candidate LLMs. 
Let $\theta_{0,i}$ denote the latent preference score of 
candidate system $i$ in the target human population, and 
collect these scores in the vector $\theta_0=(\theta_{0,1},\ldots,\theta_{0,M})^\top \in\mathbb{R}^M$. As the number of candidate systems increases, accurate estimation of $\theta_0$ requires a substantial number 
of human comparisons, which are often costly and time-consuming to collect. In contrast, machine judges, such as LLM-based evaluators, can provide pairwise comparisons at a much larger scale. This motivates us to investigate whether and how heterogeneous machine comparisons can be used to improve the estimation of human preference scores.

Suppose that pairwise comparisons are also available from 
$M$ machine judges, whose preferences may differ both from one another and from those of the target human population. The machine judges may be distinct from the candidate systems or may be the candidate systems themselves, in which case they are also allowed to evaluate their own responses. Let $s_{0r}=(S_{0,r1},\ldots,S_{0,rM})^\top\in\mathbb{R}^M$ denote the latent preference score vector of machine judge $r$, and collect these vectors in the score matrix $S_0=(s_{01},\ldots,s_{0M})^\top\in\mathbb{R}^{M\times M}$. Although individual machine judges may have different preferences, their evaluations may share common underlying dimensions, such as accuracy, coherence and helpfulness in the context of LLM evaluation. To capture this shared structure, we assume that $S_0$ has rank $d\ll M$, with singular value decomposition (SVD)
\[
    S_0=UDV^\top,
\]
where $U,V\in\mathbb{R}^{M\times d}$ have orthonormal columns and $D=\operatorname{diag}(\sigma_1,\ldots,\sigma_d)$, with 
$\sigma_1\geq\cdots\geq\sigma_d>0$.

The columns of $V$ span a common preference space, denoted by $\mathcal{S}_0=\operatorname{col}(V)$, while the rows of $UD$ characterize how individual machine judges combine these common preference directions. The common preference space may contain directions relevant to human preferences even when the average machine preference vector is far from $\theta_0$. This motivates transferring the preference space rather than individual machine preference scores.

Since the comparison probabilities depend only on score
differences, we impose the identifiability constraints
$S_0\mathbf{1}=0$ and $\mathbf{1}^\top\theta_0=0$.
For any score vector $t\in\mathbb{R}^M$, define its range as
\[
    \Delta(t)=\max_{i,k\in[M]}|t_i-t_k|,
\]
and let
\[
    \mathcal{B}(B)
    =\{t\in\mathbb{R}^M:
    \mathbf{1}^\top t=0,\ \Delta(t)\leq B\}
\]
denote the set of centred score vectors with range at most $B$. We assume that $\theta_0\in\mathcal{B}(B)$ and
$s_{0r}\in\mathcal{B}(B_M)$ for all $r\in[M]$,
where $B$ and $B_M$ are fixed positive constants.

\subsection{Pairwise comparison data}\label{sec:pcd}

For a pair of distinct candidate systems $i$ and $k$ 
with $i<k$, let $Y^M=1$ indicate that machine judge $r$ 
prefers system $i$ to system $k$, and $Y^M=0$ otherwise. 
Under the Bradley--Terry model, we assume that
\[
    \mathbb{P}(Y^M=1\mid R=r,I=i,K=k)
    =\sigma(S_{0,ri}-S_{0,rk}),
\]
where $\sigma(t)=(1+\exp(-t))^{-1}$ is the logistic function.Similarly, let $Y^H=1$ indicate that a human judge prefers 
system $i$ to system $k$, and $Y^H=0$ otherwise. The human pairwise comparisons follow
\[
    \mathbb{P}(Y^H=1\mid I=i,K=k)
    =\sigma(\theta_{0,i}-\theta_{0,k}).
\]
Let $e_i$ denote the $i$th standard basis vector in 
$\mathbb{R}^M$ and define the pairwise comparison vector 
$x_{ik}=e_i-e_k$ for $i<k$. Accordingly, for machine and 
human observations, we write $x_j^M=e_{I_j^M}-e_{K_j^M}$ 
and $x_j^H=e_{I_j^H}-e_{K_j^H}$, respectively. The corresponding comparison probabilities are given by 
$\sigma((x_j^M)^\top s_{0R_j})$ and 
$\sigma((x_j^H)^\top\theta_0)$.

We observe a machine dataset and an independent human dataset,
\[
    \mathcal{D}_M
    =\{(R_j,I_j^M,K_j^M,Y_j^M)\}_{j=1}^{N},
    \quad
    \mathcal{D}_H
    =\{(I_j^H,K_j^H,Y_j^H)\}_{j=1}^{n},
\]
where $N$ and $n$ denote the numbers of machine and human 
comparisons, respectively. We are particularly interested 
in the regime where $N\gg n$. The observations within each dataset are assumed to be independent and identically distributed. For the machine data, we assume that the judge $R_j$ and the candidate pair $(I_j^M,K_j^M)$ are independently 
and uniformly sampled from $[M]$ and the set of all unordered pairs of distinct candidate systems, respectively. While machine comparisons can often be collected under a controlled sampling design, human comparisons may arise from an existing 
evaluation process. We therefore allow the human candidate pairs $(I_j^H,K_j^H)$ to follow a potentially non-uniform distribution $\pi$. All candidate pairs are indexed such that $I_j^M<K_j^M$ and $I_j^H<K_j^H$.

\subsection{Statistical objective}

Our motivation for using machine comparisons is that human
preferences may share common preference directions with
machine judges. Recall that the machine preference space
is given by $\mathcal{S}_0=\operatorname{col}(V)$.
If $\theta_0\in\mathcal{S}_0$ and $V$ were known, estimating $\theta_0$ would only require estimating $d$ coefficients from human comparisons, rather than $M-1$ free parameters. In practice, however, $\mathcal{S}_0$ is unknown and $\theta_0$ need not lie exactly in this space.

Our objective is to estimate $\theta_0$ using both
$\mathcal{D}_M$ and $\mathcal{D}_H$. We measure the
performance of an estimator $\widehat{\theta}$ by the
normalized squared error risk
\[
    R(\widehat{\theta},\theta_0)
    =\frac{1}{M}
    \mathbb{E}\|\widehat{\theta}-\theta_0\|_2^2.
\]
We seek to improve estimation efficiency when the machine 
preference space is informative about $\theta_0$, while 
retaining the estimation rate achievable using human 
comparisons alone when it is not.

\section{Proposed Method}
In this section, we introduce APTE, which learns a common preference space from machine comparisons, estimates human preferences within this space, and adaptively combines the transferred and human-only estimators.

\subsection{Learning the machine preference space}

Since $\mathcal{S}_0=\operatorname{col}(V)$ is the row space of $S_0$, a natural approach to estimating $\mathcal{S}_0$ is to estimate $S_0$ from machine comparisons and extract its leading $d$ right singular vectors. However, estimation errors in the machine score matrix may distort the learned preference space and subsequently affect the estimation of human preference scores. To reduce the effect of the initial estimation error, we first construct a low-rank pilot estimator of $S_0$ and then apply a one-step Fisher correction 
using an independent subset of machine comparisons.

We randomly split the machine dataset $\mathcal{D}_M$ into
two independent subsets $\mathcal{D}_{M,1}$ and $\mathcal{D}_{M,2}$, with sample index ${\cal I}_{M,1}$ and ${\cal I}_{M,2}$, respectively, where $|{\cal I}_{M,1}|=N_1$ and $|{\cal I}_{M,2}|=N_2$. Using $\mathcal{D}_1$, we first construct a pilot estimator $\bar S$ of $S_0$ following \cite{li2026low}. Their method combines an initial nuclear-norm penalized estimator with two subsequent logistic regression steps to refine the candidate and judge factors. We provide the details in the Supplementary Material. 

Let $\bar s_r^\top$ denote the $r$th row of $\bar S$, and let $\bar U\in\mathbb{R}^{M\times d}$ consist of its leading $d$ left singular vectors. For machine judge $r$, define the Fisher information matrix at a score vector $s\in\mathbb{R}^M$ as
\begin{equation}
    \label{eq:apte-fisher}
    L_r(s)
    =
    \mathbb{E}_{x}
    \left\{\sigma'(x^\top s)xx^\top\right\}
    =
    \frac{2}{M(M-1)}
    \sum_{i<k}
    \sigma'(s_i-s_k)x_{ik}x_{ik}^\top,
\end{equation}
where the expectation is taken over uniformly sampled 
candidate pairs. Since pairwise comparisons depend only on score differences, $L_r(s)$ is singular along $\mathbf{1}$ but positive definite on $\mathbf{1}^{\perp}$.  

The idea of Fisher correction is to estimate the error of 
the pilot estimator $\bar s_r$ using independent machine 
comparisons. Specifically, using $\mathcal{D}_2$, we compute the empirical score for machine judge $r$ at $\bar s_r$ as
\begin{equation}
    \label{eq:apte-score}
    h_r
    =
    \frac{M}{N_2}
    \sum_{\substack{j\in\mathcal{I}_{M,2}\\ R_j=r}}
    \left\{
        Y_j^M-\sigma((x_j^M)^\top\bar s_r)
    \right\}x_j^M.
\end{equation}
Since machine judges are sampled uniformly, we have
$\mathbb{P}(R=r)=1/M$ for all $r\in[M]$. By the independence of $\mathcal{D}_1$ and $\mathcal{D}_2$ and a first-order Taylor expansion around $x^\top\bar s_r$, we obtain
\[
\begin{aligned}
&\mathbb{E}(h_r\mid\mathcal{D}_1)
=
\frac{M}{N_2}
\sum_{j\in\mathcal{I}_2}
\mathbb{E}\left[
\mathbf{1}_{\{R_j=r\}}
\left\{
Y_j^M-\sigma((x_j^M)^\top\bar s_r)
\right\}x_j^M
\mid\mathcal{D}_1
\right]\\
=&
M\mathbb{E}\left[
\mathbf{1}_{\{R=r\}}
\left\{Y^M-\sigma(x^\top\bar s_r)\right\}x
\mid\mathcal{D}_1
\right]=
M\mathbb{P}(R=r)
\mathbb{E}\left[
\left\{Y^M-\sigma(x^\top\bar s_r)\right\}x
\mid R=r,\mathcal{D}_1
\right]\\
=&
\mathbb{E}_x\left[
\left\{\sigma(x^\top s_{0r})
-\sigma(x^\top\bar s_r)\right\}x
\right]\approx
L_r(\bar s_r)(s_{0r}-\bar s_r).
\end{aligned}
\]
This suggests estimating the pilot error $s_{0r}-\bar s_r$
by applying the inverse Fisher information to $h_r$.
Since $L_r(\bar s_r)$ is singular along $\mathbf{1}$,
we obtain the correction vector $u_r$ by solving
\begin{equation}
    \label{eq:apte-correction}
    \left\{
        L_r(\bar s_r)
        +\frac{\mathbf{1}\mathbf{1}^\top}{M}
    \right\}u_r=h_r.
\end{equation}
The additional rank-one term makes the matrix invertible
without affecting the solution on $\mathbf{1}^{\perp}$.
The corrected score vector is thus given by
$
    \check s_r=\bar s_r+u_r.
$
The correction cancels the first-order conditional bias
of the pilot estimator, leaving a second-order bias
and a sampling error arising from $\mathcal{D}_2$.

Collecting the corrected score vectors across all machine
judges gives the corrected score matrix
\[
    \check S
    =(\check s_1,\ldots,\check s_M)^\top
    =\bar S+\sum_{r=1}^M e_ru_r^\top.
\]
Recall that our objective is to estimate the preference
space $\mathcal{S}_0$. Since $S_0^\top\bar U=VD(U^\top\bar U)$, we have $\operatorname{col}(S_0^\top\bar U)=\mathcal{S}_0$
provided that $U^\top\bar U$ is nonsingular. This motivates the following estimator of $\mathcal{S}_0$:
\begin{equation}
    \label{eq:apte-space}
    \check{\mathcal{S}}=\operatorname{col}(W),
    \qquad
    W=\check S^\top\bar U.
\end{equation}
If $\operatorname{rank}(W)=d$, let $H\in\mathbb{R}^{M\times d}$
be an orthonormal basis of $\check{\mathcal{S}}$
obtained by a thin QR decomposition of $W$. The orthogonal
projector onto $\check{\mathcal{S}}$ is then given by
\[
    \check P=HH^\top=W(W^\top W)^{-1}W^\top.
\]
If $\operatorname{rank}(W)<d$, we use only the human-only
estimator described in the next subsection.

\begin{remark}
Rather than performing another SVD of the corrected matrix
$\check S$, we use the pilot singular vectors $\bar U$,
which are independent of the correction sample $\mathcal{D}_2$. This allows us to directly analyze the conditional bias and variance of the corrected factor $W$, while avoiding an additional SVD of an $M\times M$ matrix. Unlike debiasing methods designed for inference on individual preference scores \citep{li2026llm,li2026low}, our Fisher correction aims to improve the estimation of preference directions relevant to the target human population.
\end{remark}

\begin{remark}
Although $W$ is an $M\times d$ matrix, Fisher
correction does not necessarily preserve its column rank.
Since $W=VD(U^\top\bar U)+(\check S-S_0)^\top\bar U$,
Weyl's inequality \citep{stewart1990matrix} gives
\[
    \sigma_d(W)
    \geq
    \sigma_d(S_0)\sigma_{\min}(U^\top\bar U)
    -\|(\check S-S_0)^\top\bar U\|_{\mathrm{op}}.
\]
Thus, $W$ has rank $d$ whenever the right-hand side
is positive. We establish this full-rank property
with high probability in the proof of
Theorem~\ref{thm:apte-rate}.
\end{remark}

\subsection{Human preference estimation}

Having estimated the machine preference space
$\check{\mathcal{S}}$, we seek to estimate $\theta_0$
by restricting the human preference scores to this space.
Since $\check{\mathcal{S}}=\operatorname{col}(H)$, any
score vector in $\check{\mathcal{S}}$ can be expressed as
$\theta=H\beta$ for some $\beta\in\mathbb{R}^d$.
Under this representation, the human comparison probability
is modelled as
\[
    \mathbb{P}(Y^H=1\mid I=i,K=k)
    =\sigma(x_{ik}^\top H\beta).
\]
With $H$ estimated from machine comparisons, we only need
to estimate the coefficient vector $\beta$ from human
comparisons. This reduces the number of free parameters
from $M-1$ to $d$ and can improve estimation efficiency
when $\check{\mathcal{S}}$ provides a good approximation
to $\theta_0$.

Since $\theta_0\in\mathcal{B}(B)$, a natural restriction
is to impose $\Delta(H\beta)\leq B$. However, the best
Euclidean approximation to $\theta_0$ within
$\check{\mathcal{S}}$, given by $\check P\theta_0$,
may not satisfy this constraint. To accommodate the
potential increase in score range, we allow an enlarged
range of $2B$ and impose $\Delta(H\beta)\leq 2B$.

To estimate $\theta_0$, we randomly split the human dataset $\mathcal{D}_H$ into
two independent subsets $\mathcal{D}_{H,1}$ and $\mathcal{D}_{H,2}$, with sample index ${\cal I}_{H,1}$ and ${\cal I}_{H,2}$, respectively, where $|{\cal I}_{H,1}|=n_1$ and $|{\cal I}_{H,2}|=n_2$. Let $\ell(y,t)=\log(1+\exp(t))-yt$ denote the logistic
loss. When $H$ is available, we construct the transferred estimator
\begin{equation}
    \label{eq:apte-transfer}
   \widetilde{\theta}_T=H\widetilde{\beta}_T, \quad \widetilde{\beta}_T
    \in
    \arg\min_{\substack{\beta\in\mathbb{R}^d\\
                       \Delta(H\beta)\leq 2B}}
    \frac{1}{n_1}
    \sum_{j\in\mathcal{I}_{H,1}}
    \ell\big(Y_j^H,(x_j^H)^\top H\beta\big).
\end{equation}
Equivalently, the transferred estimator can be written as
\begin{equation}
    \widetilde{\theta}_T
    \in
    \arg\min_{\theta\in
        \check{\mathcal{S}}\cap\mathcal{B}(2B)}
    \frac{1}{n_1}
    \sum_{j\in\mathcal{I}_{H,1}}
    \ell\big(Y_j^H,(x_j^H)^\top\theta\big).
\end{equation}
Finally, we project
it back onto the original parameter space $\mathcal{B}(B)$. Specifically, we define 
\begin{equation}
    \label{eq:apte-projection}
    \widehat{\theta}_T=
    \Pi_{\mathcal{B}(B)}(\widetilde{\theta}_T).
\end{equation}
where $\Pi_{\mathcal{B}(B)}$ denotes the Euclidean
projection onto $\mathcal{B}(B)$.

Since the learned machine preference space may not 
provide a good approximation to $\theta_0$, we also 
construct a human-only estimator
\begin{equation}
    \label{eq:apte-human}
    \widehat{\theta}_H
    \in
    \arg\min_{\theta\in\mathcal{B}(B)}
    \frac{1}{n_1}
    \sum_{j\in\mathcal{I}_{H,1}}
    \ell\big(Y_j^H,(x_j^H)^\top\theta\big).
\end{equation}
For both optimization problems, if the minimizer is 
not unique, we select the one with the smallest 
Euclidean norm.

\subsection{Adaptive transfer via exponential aggregation}
The usefulness of the learned machine preference space
depends on its ability to approximate $\theta_0$, which
is unknown in practice. To adapt to the degree of
agreement between human and machine preferences, we
combine $\widehat{\theta}_H$ and $\widehat{\theta}_T$
using exponential weights determined by their predictive
performance on independent human comparisons. The exponential aggregation scheme is built on
the statistical aggregation literature
\citep{yang2000combining,audibert2009fast}.

We first consider the two estimators $\widehat{\theta}_H$
and $\widehat{\theta}_T$ constructed from
$\mathcal{D}_{H,1}$. We sequentially
update their aggregation weights using the human
comparisons in $\mathcal{D}_{H,2}$. Specifically, for $q\in\{H,T\}$, define
\begin{equation}
    \label{eq:apte-weights}
    w_{q,j}
    =
    \frac{
        \exp\left\{
            -\eta
            \sum_{\substack{s\in\mathcal{I}_{H,2}\\s<j}}
            \ell\big(Y_s^H,(x_s^H)^\top
            \widehat{\theta}_q\big)
        \right\}
    }{
        \displaystyle
        \sum_{k\in\{H,T\}}
        \exp\left\{
            -\eta
            \sum_{\substack{s\in\mathcal{I}_{H,2}\\s<j}}
            \ell\big(Y_s^H,(x_s^H)^\top
            \widehat{\theta}_k\big)
        \right\}
    },
\end{equation}
where $\eta=\exp(-B)$. This assigns a larger weight
to the estimator with a smaller cumulative logistic
loss. We then average the weighted estimators over
the validation sample to obtain
\begin{equation}
    \label{eq:apte-aggregation}
    \widehat{\theta}^{(1)}
    =
    \frac{1}{n_2}
    \sum_{j\in\mathcal{I}_{H,2}}
    \left(
        w_{H,j}\widehat{\theta}_H+
        w_{T,j}\widehat{\theta}_T
    \right).
\end{equation}
If the transferred estimator is unavailable, we set
$\widehat{\theta}^{(1)}=\widehat{\theta}_H$.

\begin{algorithm}
\caption{Adaptive Preference Transfer Estimator (APTE)}
\label{alg:apte}
\small
\begin{algorithmic}[1]
\Require Machine data $\mathcal{D}_M$, human data
$\mathcal{D}_H$, rank $d$, range bound $B$, and split
sizes $N_1,N_2,n_1,n_2$.
\Ensure Human preference estimator
$\widehat{\theta}_{\mathrm{APTE}}$.

\Statex \textbf{Step 1. Learning the machine preference space}
\State Split $\mathcal{D}_M$ into $\mathcal{D}_{M,1}$
and $\mathcal{D}_{M,2}$.
\State Obtain the pilot $\bar S$ and its leading $d$
left singular vectors $\bar U$ using $\mathcal{D}_{M,1}$.
\State Apply Fisher correction using
\eqref{eq:apte-fisher}--\eqref{eq:apte-correction}
and obtain $W$ and $\check{\mathcal{S}}$ by
\eqref{eq:apte-space}.
\State If $\operatorname{rank}(W)=d$, obtain $H$
by thin QR decomposition; If $\operatorname{rank}(W)<d$, proceed to Step 2
without $H$.

\Statex \textbf{Step 2. Human preference estimation and aggregation}
\State Split $\mathcal{D}_H$ into $\mathcal{D}_{H,1}$
and $\mathcal{D}_{H,2}$.
\For{$(f,g)\in\{(1,2),(2,1)\}$}
    \State Estimate $\widehat{\theta}_H$ using
    $\mathcal{D}_{H,f}$ by \eqref{eq:apte-human}.
    \If{$H$ is available}
        \State Obtain $\widehat{\theta}_T$ using
        $\mathcal{D}_{H,f}$ by \eqref{eq:apte-transfer}
        and \eqref{eq:apte-projection}.
        \State Obtain $\widehat{\theta}^{(f)}$ using
        $\mathcal{D}_{H,g}$ by
        \eqref{eq:apte-weights}--\eqref{eq:apte-aggregation}.
    \Else
        \State Set
        $\widehat{\theta}^{(f)}=\widehat{\theta}_H$.
    \EndIf
\EndFor
\State \Return $\widehat{\theta}_{\mathrm{APTE}}$
by \eqref{eq:apte-final}.
\end{algorithmic}
\end{algorithm}

To make use of both subsets for estimation and validation,
we exchange the roles of $\mathcal{D}_{H,1}$ and
$\mathcal{D}_{H,2}$ and repeat the above procedure to obtain
$\widehat{\theta}^{(2)}$. The final estimator, termed adaptive preference transfer estimator (APTE), is defined as
\begin{equation}
    \label{eq:apte-final}
    \widehat{\theta}_{\mathrm{APTE}}
    =
    \frac{1}{2}
    \left(
        \widehat{\theta}^{(1)}
        +
        \widehat{\theta}^{(2)}
    \right).
\end{equation}
Since both candidate estimators belong to
$\mathcal{B}(B)$ and $\mathcal{B}(B)$ is convex,
we have $\widehat{\theta}_{\mathrm{APTE}}\in\mathcal{B}(B)$.

The complete procedure is summarized in Algorithm~\ref{alg:apte}.

\section{Theory}\label{sec:the}
In this section, we establish the theoretical properties and minimax optimality of APTE. Recall that $\mathcal{S}_0=\operatorname{col}(V)$ is the
population machine preference space. Since $\theta_0$
need not belong to $\mathcal{S}_0$, we define its best
bounded approximation within $\mathcal{S}_0$ as
\begin{equation}
    s_0^\star
    =
    \arg\min_{s\in\mathcal{S}_0\cap\mathcal{B}(B)}
    \|\theta_0-s\|_2^2.
    \label{eq:population-comparator}
\end{equation}
Since $s_0^\star\in\mathcal{S}_0$, we can write
$s_0^\star=Vb$ for some $b=(b_1,\ldots,b_d)^\top
\in\mathbb{R}^d$. Define
\begin{equation}
    \epsilon^2
    =
    \frac{1}{M}\|\theta_0-s_0^\star\|_2^2,
    \qquad
    \omega_0
    =
    M\|D^{-1}b\|_2^2
    =
    M\sum_{j=1}^d\frac{b_j^2}{\sigma_j^2}.
    \label{eq:mismatch-information}
\end{equation}
The quantity $\epsilon^2$ measures the discrepancy
between human preferences and the machine preference
space, with $\epsilon=0$ if and only if
$\theta_0\in\mathcal{S}_0$. The quantity $\omega_0$
characterizes the strength of machine signals in
directions relevant to human preferences. In particular,
for a fixed $\|b\|_2$, $\omega_0$ is smaller when
$s_0^\star$ is more concentrated along directions
associated with larger singular values. Note that
$
\omega_0
=
M\min_{a:S_0^\top a=s_0^\star}\|a\|_2^2,
$
which connects our directional quantity to the
target--source relevance studied in active multi-task
representation learning \citep{chen2022active}.

\subsection{Directional accuracy of the learned preference space}

We first investigate how accurately the learned machine
preference space $\check{\mathcal{S}}$ approximates
$s_0^\star$. For a vector $s\in\mathbb{R}^M$ and a nonempty set
$\mathcal{A}\subseteq\mathbb{R}^M$, define $\operatorname{dist}(s,\mathcal{A})= \inf_{u\in\mathcal{A}}\|s-u\|_2$.

\begin{theorem}
\label{thm:directional}
Suppose that the pilot estimator $\bar S$ is row-centred,
$\max_{r\in[M]}\Delta(\bar s_r)\leq B_M+1$, and
$U^\top\bar U$ is nonsingular. Then, conditional on
$\mathcal{D}_{M,1}$, we have
\begin{equation}
\begin{aligned}
    \frac{1}{M}
    \mathbb{E}\left\{
        \operatorname{dist}^2
        (s_0^\star,\check{\mathcal{S}})
        \mid\mathcal{D}_{M,1}
    \right\}\leq
    \frac{C\omega_0}
    {\sigma_{\min}^2(U^\top\bar U)}
    \left[
        \frac{M}{N_2}
        +
        \frac{1}{M}\sum_{r=1}^M
        \mathbb{E}_x
        \left\{x^\top(\bar s_r-s_{0r})\right\}^4
    \right],
\end{aligned}
\end{equation}
where $C=1/\{2\sigma'(B_M+1)^2\}$ and the expectation
$\mathbb{E}_x$ is taken over uniformly sampled candidate
pairs.
\end{theorem}

Theorem~\ref{thm:directional} shows that the approximation
error is smaller when $\omega_0$ is small and the estimated
left singular space is close to the true one. The first and second terms in the bound arise from the conditional variance and squared conditional bias of the Fisher correction, respectively.

We next specialize Theorem~\ref{thm:directional} to
the pilot estimator introduced by \citet{li2026low}.
To this end, we impose the following assumption.

\begin{assumption}
\label{ass:machine-signal}
The rank $d$ is fixed, and there exists a constant
$c_0>0$, independent of $M$, such that
$\sigma_d(S_0)\geq c_0M$.
\end{assumption}

Assumption \ref{ass:machine-signal} ensures that the shared machine preference space can be consistently estimated from sparse comparisons. Within this space, the singular values may differ substantially,
and the accuracy of estimating human preference directions depends on the corresponding singular values. We next specialize Theorem~\ref{thm:directional} to
the pilot estimator of \citet{li2026low}.

\begin{corollary}
\label{cor:directional-rate}
Suppose that Assumption~\ref{ass:machine-signal} holds
and that the conditions of \citet[Theorem 3.1]{li2026low}
hold for the row-centred pilot estimator $\bar S$.
Then, with probability at least $1-N_1^{-a}$,
\begin{equation}
    \|\bar S-S_0\|_{\max}
    \leq
    C\sqrt{\frac{M\log^c(N_1M)}{N_1}},
    \label{eq:pilot-rate}
\end{equation}
where $a\geq 1,c>0$ are fixed constants. On the event
that \eqref{eq:pilot-rate} holds, if $N_1\asymp N_2\asymp N$ and
$N\gtrsim M\log^{2c}(NM)$, we have
\begin{equation}
\label{eq:directional-rate}
    \frac{1}{M}
    \mathbb{E}\left\{
        \operatorname{dist}^2
        (s_0^\star,\check{\mathcal{S}})
        \mid\mathcal{D}_{M,1}
    \right\}
    \leq C\frac{\omega_0 M}{N}.
\end{equation}
Here $C$ denotes a generic positive constant independent
of $M$, $N_1$ and $N_2$.
\end{corollary}

Corollary~\ref{cor:directional-rate} shows that, with
sufficient machine comparisons, the squared bias term
in Theorem~\ref{thm:directional} is no larger than the
variance term, yielding a directional approximation
error bound of order $\omega_0 M/N$.

\subsection{Adaptive risk bounds for human preference estimation}

We next study the estimation error of human preferences
conditional on the machine data $\mathcal{D}_M$.
We first establish risk bounds for the human-only and
transfer estimators, and then investigate how adaptive
aggregation combines the two estimators.

\begin{assumption}
\label{ass:human-design}
There exist constants $0<c_\pi\leq C_\pi<\infty$,
independent of $M$, such that
\[
    \frac{c_\pi}{M}
    \left(I_M-\frac{\mathbf{1}\mathbf{1}^\top}{M}\right)
    \preceq
    \mathbb{E}\{x^H(x^H)^\top\}
    \preceq
    \frac{C_\pi}{M}
    \left(I_M-\frac{\mathbf{1}\mathbf{1}^\top}{M}\right).
\]
\end{assumption}

Assumption~\ref{ass:human-design} allows for non-uniform
sampling of human comparison pairs. In particular,
under uniform sampling,
\[
    \mathbb{E}\{x^H(x^H)^\top\}
    =
    \frac{2}{M-1}
    \left(I_M-\frac{\mathbf{1}\mathbf{1}^\top}{M}\right),
\]
so that Assumption~\ref{ass:human-design} is satisfied.

\begin{theorem}
\label{thm:adaptive-risk}
Suppose that Assumption~\ref{ass:human-design} holds
and that $n_1\asymp n_2\asymp n$.
Conditional on $\mathcal{D}_M$, the human-only estimator
satisfies
\begin{equation}
\label{eq:human-only-risk}
    \frac{1}{M}
    \mathbb{E}\left(
        \|\hat\theta_H-\theta_0\|_2^2
        \mid\mathcal{D}_M
    \right)
    \leq C\frac{M-1}{n_1}.
\end{equation}
If $\operatorname{rank}(W)=d$, the transfer estimator
satisfies
\begin{equation}
\label{eq:transfer-risk}
\begin{aligned}
    \frac{1}{M}
    \mathbb{E}\left(
        \|\hat\theta_T-\theta_0\|_2^2
        \mid\mathcal{D}_M
    \right)\leq
    C\left\{
        \frac{d}{n_1}
        +
        \frac{1}{M}\operatorname{dist}^2
        \left(
            \theta_0,
            \check{\mathcal{S}}\cap\mathcal{B}(2B)
        \right)
    \right\}.
\end{aligned}
\end{equation}
Furthermore, the adaptive preference transfer estimator
satisfies
\begin{equation}
\label{eq:adaptive-risk}
\begin{aligned}
    \frac{1}{M}
    \mathbb{E}\left(
        \|\hat\theta_{\mathrm{APTE}}-\theta_0\|_2^2
        \mid\mathcal{D}_M
    \right)\leq
    C\min\left\{
        \frac{M-1}{n},
        \frac{d}{n}
        +
        \frac{1}{M}\operatorname{dist}^2
        \left(
            \theta_0,
            \check{\mathcal{S}}\cap\mathcal{B}(2B)
        \right)
    \right\}
    +\frac{C}{n}.
\end{aligned}
\end{equation}
If $\operatorname{rank}(W)<d$, the estimator reduces
to the human-only procedure and satisfies
\begin{equation}
\label{eq:adaptive-risk-only}
\begin{aligned}
    \frac{1}{M}
    \mathbb{E}\left(
        \|\hat\theta_{\mathrm{APTE}}-\theta_0\|_2^2
        \mid\mathcal{D}_M
    \right)
    \leq C\frac{M-1}{n}.
\end{aligned}
\end{equation}
Here $C$ denotes a generic positive constant independent
of $M$, $d$, $n$ and $N$.
\end{theorem}

Theorem~\ref{thm:adaptive-risk} shows that transfer reduces the estimation error from order $M/n$ to $d/n$ at the expense of an approximation error $\frac{1}{M}\operatorname{dist}^2\left(\theta_0, \check{\mathcal{S}}\cap\mathcal{B}(2B)
\right)$. When $d \ll M$ and the learned machine preference space closely approximates human preferences, this yields a substantially tighter risk bound. Without knowing the approximation error in advance, adaptive aggregation automatically attains the smaller of the two bounds up to a constant factor and an $O(1/n)$ remainder. In the next section, we characterize this approximation error to establish the end-to-end convergence rate of APTE.

\subsection{Convergence rates of APTE}

Combining the directional approximation bound in
Theorem~\ref{thm:directional} with the adaptive risk
bound in Theorem~\ref{thm:adaptive-risk}, we now
establish the convergence rate of the proposed
estimator.

\begin{theorem}
\label{thm:apte-rate}
Suppose that Assumptions~\ref{ass:machine-signal}
and \ref{ass:human-design} hold and that the
row-centred pilot estimator $\bar S$ satisfies
\eqref{eq:pilot-rate} with probability at least
$1-N_1^{-a}$.
Let $n_1\asymp n_2\asymp n$ and
$N_1\asymp N_2\asymp N$. If
\[
    N\gtrsim
    M\max\left\{
        \log^{2c}(NM),\log(NM)
    \right\},
\]
with a sufficiently large implied constant in the
sample size condition, then, for sufficiently large
$M$, we have
\begin{equation}
\label{eq:apte-rate}
\begin{aligned}
    R(\hat\theta_{\mathrm{APTE}},\theta_0)
    \leq
    C\min\left\{
        \frac{M}{n},
        \frac{d}{n}+\epsilon^2
        +\frac{\omega_0 M}{N}
    \right\}
    +\frac{C}{n}.
\end{aligned}
\end{equation}
Here $C$ denotes a generic positive constant independent
of $M$, $n$ and $N$.
\end{theorem}

The benefit of transfer learning can be understood
through the following risk decomposition:
\[
\begin{aligned}
    R(\hat\theta_{\mathrm{APTE}},\theta_0)&\lesssim \min\left\{
        \underbrace{\frac{M}{n}}_{\text{Human-only estimation}},
        \underbrace{\frac{d}{n}}_{\text{Low-dimensional estimation}}
        +\underbrace{\epsilon^2}_{\text{Preference discrepancy}}
        \right.\\
         &\left. \qquad\qquad+
        \underbrace{\frac{\omega_0 M}{N}}_{\text{Machine space estimation}}
    \right\}
   +
    \underbrace{\frac{C}{n}}_{\text{Aggregation cost}}
    .
\end{aligned}
\]
The use of machine preferences reduces the estimation error
from order $M/n$ to $d/n$, but introduces two
additional sources of error. The discrepancy term
$\epsilon^2$ measures how well the population machine
preference space approximates human preferences,
whereas the directional estimation error $\omega_0M/N$
measures how accurately the relevant machine preference
directions are learned from machine comparisons.

Comparing the two terms in the minimum, the transfer
risk bound is smaller when
\[
    \epsilon^2+\frac{\omega_0 M}{N}
    <
    \frac{M-d}{n}.
\]
In particular, if $d=o(M),\epsilon^2=o(M/n),\frac{\omega_0 n}{N}=o(1)$,
then
\[
    R(\hat\theta_{\mathrm{APTE}},\theta_0)
    =o(M/n).
\]
Furthermore, if $\epsilon^2\lesssim\frac{d}{n},N\gtrsim\frac{\omega_0 Mn}{d}$, then APTE achieves the low-dimensional estimation rate
\[
    R(\hat\theta_{\mathrm{APTE}},\theta_0)
    \lesssim\frac{d}{n}.
\]
A smaller $\omega_0$ therefore reduces the number of
machine comparisons required to achieve this rate.
This highlights the importance of machine signal
strength along directions relevant to human preferences.

When the machine preference space provides a poor
approximation to human preferences, the adaptive
aggregation procedure ensures that APTE retains the
human-only risk bound of order $M/n$. This adaptation
is achieved without prior knowledge of either
$\epsilon^2$ or $\omega_0$.

\subsection{Minimax optimality}

We next investigate whether the rate established in
Theorem~\ref{thm:apte-rate} can be improved.
For $\bar\epsilon\geq 0$ and $\bar\omega>0$, define
\[
    \mathcal{P}(\bar\epsilon,\bar\omega)
    =
    \left\{
        (\theta_0,S_0):
        \epsilon^2\leq\bar\epsilon^2,\ 
        \omega_0\leq\bar\omega
    \right\},
\]
where $(\theta_0,S_0)$ satisfies the model conditions
and Assumption~\ref{ass:machine-signal}.
The following theorem establishes a minimax lower
bound over $\mathcal{P}(\bar\epsilon,\bar\omega)$.

\begin{theorem}
\label{thm:minimax}
Suppose that Assumptions~\ref{ass:machine-signal}
and \ref{ass:human-design} hold, with
$0<c_0\leq B_M/(8d)$.
Let $0\leq\bar\epsilon\leq B/2$ and
$0<\bar\omega\leq B^2/(4c_0^2)$,
if $M\geq 8d$, $N\geq M$ and
$n\bar\omega\geq d$, then
\begin{equation}
\label{eq:minimax-lower}
    \inf_{\hat\theta}
    \sup_{(\theta_0,S_0)\in
        \mathcal{P}(\bar\epsilon,\bar\omega)}
    R(\hat\theta,\theta_0)
    \geq
    C\min\left\{
        \frac{M}{n},
        \frac{d}{n}+\bar\epsilon^2
        +\frac{\bar\omega M}{N}
    \right\},
\end{equation}
where the infimum is taken over all estimators based
on both human and machine samples, and $C>0$ is
a constant independent of $M$, $n$, $N$,
$\bar\epsilon$ and $\bar\omega$.
\end{theorem}

Under the conditions of Theorem~\ref{thm:apte-rate},
provided that the pilot accuracy condition holds
uniformly over $\mathcal{P}(\bar\epsilon,\bar\omega)$,
Theorems~\ref{thm:apte-rate} and \ref{thm:minimax}
together yield
\[
\begin{aligned}
    \sup_{(\theta_0,S_0)\in
    \mathcal{P}(\bar\epsilon,\bar\omega)}
    R(\hat\theta_{\mathrm{APTE}},\theta_0)
    \asymp
    \inf_{\hat\theta}
    \sup_{(\theta_0,S_0)\in
    \mathcal{P}(\bar\epsilon,\bar\omega)}
    R(\hat\theta,\theta_0)\asymp
    \min\left\{
        \frac{M}{n},
        \frac{d}{n}+\bar\epsilon^2
        +\frac{\bar\omega M}{N}
    \right\}.
\end{aligned}
\]
Thus, APTE achieves the minimax optimal rate over
$\mathcal{P}(\bar\epsilon,\bar\omega)$ without prior
knowledge of $\bar\epsilon$ or $\bar\omega$. To the best of our knowledge, this is the first minimax
characterization of transfer learning for human preference estimation that explicitly accounts for both preference discrepancy and directional machine signal strength.

\begin{figure}[t]
    \centering
    \includegraphics[width=\textwidth]{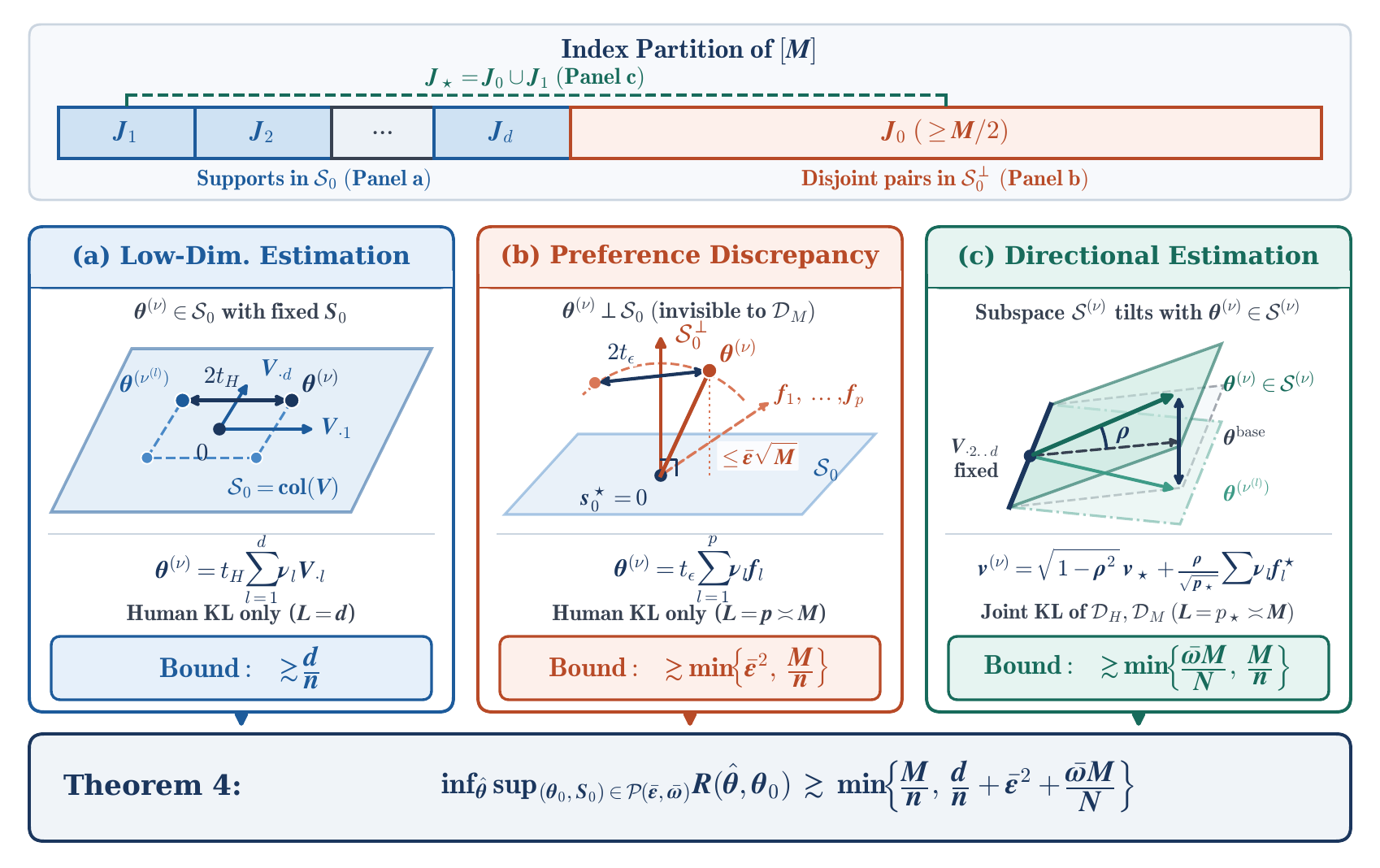}
    \caption{Illustration of the minimax lower bound proof for Theorem~\ref{thm:minimax}, illustrating the index partition of $[M]$ (top), the three Assouad hypercube constructions for low-dimensional estimation, preference discrepancy, and directional estimation (middle), and their combination into the final rate (bottom).}
    \label{fig:minimax}
\end{figure}

\noindent\textbf{Proof Sketch.} Figure~\ref{fig:minimax} illustrates the main idea
of the proof of Theorem~\ref{thm:minimax}.
We first partition the candidate set $[M]$ into
disjoint blocks $J_1,\ldots,J_d$ and a remainder
$J_0$ with $|J_0|\geq M/2$.
Each right singular vector $V_{\cdot l}$ has an
equal number of positive and negative entries of
equal magnitude on $J_l$, and zero entries elsewhere.
This ensures that the columns of $V$ are centred
and orthogonal. Let $\nu$ be a vector of signs
taking values in $\{-1,1\}$, and let $\theta^{(\nu)}$
denote the corresponding human preference vector.

In panel (a), we fix $S_0$ and construct
$\theta^{(\nu)}$ as a linear combination of
$V_{\cdot 1},\ldots,V_{\cdot d}$ with different
coefficient signs. Since only human comparisons
provide information about these coefficients,
we obtain the lower bound $d/n$.
In panel (b), we divide $J_0$ into
$p=\lfloor |J_0|/2\rfloor$ disjoint pairs, each
defining a unit vector $f_l$ of the form
$(e_i-e_k)/\sqrt{2}$. We construct $\theta^{(\nu)}$
as a signed linear combination of these vectors.
Since these vectors are orthogonal to
$\mathcal{S}_0$, we have $s_0^\star=0$.
Keeping $S_0$ fixed yields the discrepancy lower
bound $\min\{\bar\epsilon^2,M/n\}$.
In panel (c), we use $J_\star=J_0\cup J_1$ to
construct a fixed direction $v_\star$ and orthogonal
perturbation directions $f_1^\star,\ldots,f_{p_\star}^\star$,
where $p_\star=\lfloor |J_\star|/4\rfloor$.
We perturb the first right singular vector, denoted
by $v^{(\nu)}$, while keeping the other singular
vectors and singular values unchanged.
Human preferences are constructed as a scalar
multiple of $v^{(\nu)}$, so that $\epsilon^2=0$.
In this case, both human and machine comparisons
provide information about the perturbed direction,
yielding the lower bound
$\min\{\bar\omega M/N,M/n\}$.

In all three constructions, neighbouring models
differ in only one component of $\nu$.
We choose the perturbation magnitude so that
their KL divergence is small enough to apply
Assouad's lemma \citep{tsybakov2009introduction}.
Taking the maximum of the three lower bounds
establishes Theorem~\ref{thm:minimax}. Notably, the lower bound shows that even when human preferences lie exactly in the machine preference space, estimating the relevant machine preference directions remains an unavoidable source of error.

\subsection{The benefit of Fisher correction}

In this section, we finally investigate whether Fisher correction improves the final estimation of human preferences. Let $\bar S_N$ be a pilot estimator constructed using all $N$ machine comparisons, and let $\bar V_N$ contain its leading $d$ right singular vectors.
Define the uncorrected machine preference space as
\[
    \bar{\mathcal{S}}_N=\operatorname{col}(\bar V_N).
\]
Let $\hat\theta^{\mathrm{raw}}_{\mathrm{APTE}}$ and
$\hat\theta^{\mathrm{cor}}_{\mathrm{APTE}}$ denote the APTE estimators constructed using $\bar{\mathcal{S}}_N$ and
$\check{\mathcal{S}}$, respectively.
Both estimators use the same total number of machine
comparisons and the same human estimation and
aggregation procedures.

\begin{theorem}
\label{thm:fisher-benefit}
Suppose that Assumptions~\ref{ass:machine-signal}
and \ref{ass:human-design} hold, and that the
row-centred pilot estimators $\bar S$ and $\bar S_N$
satisfy \eqref{eq:pilot-rate} with probability at least
$1-N_1^{-a}$ and $1-N^{-a}$, respectively, for some
fixed $a\geq 1$, with $N_1$ replaced by $N$ for
$\bar S_N$. Assume that $\epsilon^2=o(1)$ and that there exist fixed constants $\delta_0,c_\theta>0$ such that
$\Delta(s_0^\star)\leq B-\delta_0$ and $\frac{1}{M}\|\theta_0\|_2^2\geq c_\theta$.
Let $n_1\asymp n_2\asymp n\asymp M$,
$N_1\asymp N_2\asymp N$, and $N/M^2\to\infty$,
then
\begin{equation}
\label{eq:fisher-risk-comparison}
\begin{aligned}
    M\left\{
        R(\hat\theta^{\mathrm{raw}}_{\mathrm{APTE}},\theta_0)
        -
        R(\hat\theta^{\mathrm{cor}}_{\mathrm{APTE}},\theta_0)
    \right\}\geq
    \frac{1}{2}\mathbb{E}\operatorname{dist}^2
    (s_0^\star,\bar{\mathcal{S}}_N)
    -CM\epsilon^2-o(1),
\end{aligned}
\end{equation}
where $C>0$ is independent of $M$, $n$ and $N$. In particular, if $\liminf_{M\to\infty}
    \mathbb{E}\operatorname{dist}^2
    (s_0^\star,\bar{\mathcal{S}}_N)>0$ and
$M\epsilon^2
    =
    o\left(
        \mathbb{E}\operatorname{dist}^2
        (s_0^\star,\bar{\mathcal{S}}_N)
    \right)$,
then
\begin{equation}
\label{eq:fisher-strict-improvement}
    \liminf_{M\to\infty}
     M\left\{
        R(\hat\theta^{\mathrm{raw}}_{\mathrm{APTE}},\theta_0)
        -
        R(\hat\theta^{\mathrm{cor}}_{\mathrm{APTE}},\theta_0)
    \right\}>0.
\end{equation}
\end{theorem}

Theorem~\ref{thm:fisher-benefit} shows that Fisher
correction can strictly reduce the estimation risk
even when both procedures use the same number of
machine comparisons. The improvement occurs when the preference discrepancy is sufficiently small relative to the approximation error of the uncorrected machine preference space. Fisher correction reduces pilot bias
at the cost of additional variance and is more effective when the machine sample size is sufficiently large. We also note that this result does not depend on the specific construction of the pilot estimator.

\section{Simulation Studies}\label{sec:sim}

In this section, we conduct five simulation studies to evaluate the finite-sample performance of APTE and investigate the effects of human sample size, preference discrepancy, machine judge heterogeneity, directional signal strength and Fisher correction.

\subsection{Simulation setup}

We generate human and machine comparisons from the
Bradley--Terry models described in Section~\ref{sec:pcd}.
Unless otherwise specified, we construct the machine
preference matrix $S_0=UDV^\top$ with rank $d=3$ as follows.
Let $t_i=2\pi i/M+\xi$, $i=1,\ldots,M$, where
$\xi\sim\mathrm{Unif}(0,2\pi)$. We set
\[
    V_{i\cdot}
    =\sqrt{\frac{2}{M}}
    \bigl(\cos(2t_i),\sin(2t_i),\cos(t_i)\bigr).
\]
For even $M$, we construct $U$ by setting
\[
    \begin{pmatrix}
        U_{r\cdot}\\
        U_{r+\frac{M}{2},\cdot}
    \end{pmatrix}
    =
    \frac{1}{\sqrt M}
    \begin{pmatrix}
        \sqrt{2}\cos(4\pi r/M) &
        \sqrt{2}\sin(4\pi r/M) &
        \rho+\sqrt{1-\rho^2}\\
        -\sqrt{2}\cos(4\pi r/M) &
        -\sqrt{2}\sin(4\pi r/M) &
        \rho-\sqrt{1-\rho^2}
    \end{pmatrix},
\]
for $r=1,\ldots,M/2$, where $\rho\in[0,1]$ controls
the common component of machine preferences.
By construction, $U^\top U=V^\top V=I_3$ and
$V^\top\mathbf{1}=0$. We set $\rho=0.2$ and
\[
    D=\kappa M\,\mathrm{diag}(1,0.8,0.2),
\]
where $\kappa$ is chosen such that
$\max_{r\in[M]}\Delta(s_{0r})\leq4$.
The choice of $\kappa$ is given in the Supplementary Material.

Let $v_j$ denote the $j$th column of $V$. We generate
the human preference scores as
\[
    \theta_0
    =0.65\sqrt{M}\cos\phi\,v_j
    +0.65\sqrt{2}\sin\phi
    \bigl(\sin(t_1),\ldots,\sin(t_M)\bigr)^\top,
\]
where $\phi\in[0,\pi/2]$ controls the discrepancy between human preferences and the machine preference space, and $j\in\{1,2,3\}$ controls the directional signal strength. Under this construction,
\[
    \epsilon^2=0.65^2\sin^2\phi,\qquad
    \omega_0=\frac{0.65^2M^2\cos^2\phi}{\sigma_j^2}.
\]
Unless otherwise specified, we set $j=3$.

Given $S_0$ and $\theta_0$, we independently generate
$N$ machine comparisons and $n$ human comparisons.
Machine judges are sampled uniformly from $[M]$, and
candidate pairs are sampled uniformly with replacement
from all $\binom{M}{2}$ distinct pairs, independently
of the machine judges. Throughout the simulations, we fix $B=2.8$ and $B_M=8.5$, which are upper bounds on the ranges of human and machine preference scores, respectively. Unless otherwise specified, we set $M=100$ and $N=320000$. For APTE, we take $N_1=\lfloor N/3\rfloor$, $N_2=N-N_1$ and
$n_1=n_2=n/2$.

We compare APTE with three competing methods:
(i) H-BT, the Bradley--Terry estimator based only on human comparisons \citep{bradley1952rank};
(ii) BTTL-bounded, a range-constrained version of the
transfer learning method of \citet{hermes2024multi},
which transfers preferences from selected machine judges; and (iii) PPI-BT, an adaptation of the prediction-powered ranking method of \citet{sargent2026prediction}, using
the average predicted comparison probabilities across
machine judges. To examine the benefit of Fisher correction, we also consider Raw-APTE, which estimates the machine preference space directly from the pilot estimator constructed using all machine comparisons. For pilot estimation, we follow \citet{li2026low}, using a nuclear-norm penalized initialization followed by two logistic regression steps to refine the candidate and judge factors. Implementation and tuning details are provided in the Supplementary
Material.

We measure estimation accuracy by the mean squared error $\mathrm{MSE}(\widehat{\theta})=
M^{-1}\|\widehat{\theta}-\theta_0\|_2^2$
and ranking accuracy by Kendall's rank correlation
coefficient $\tau_b$ between $\widehat{\theta}$ and $\theta_0$. For each setting, we conduct 50 independent Monte Carlo replications and report the average MSE and Kendall's $\tau_b$, with error bars indicating one Monte Carlo standard error.

\subsection{Effect of human sample size}

\begin{figure}[t]
    \centering
    \includegraphics[width=\linewidth]{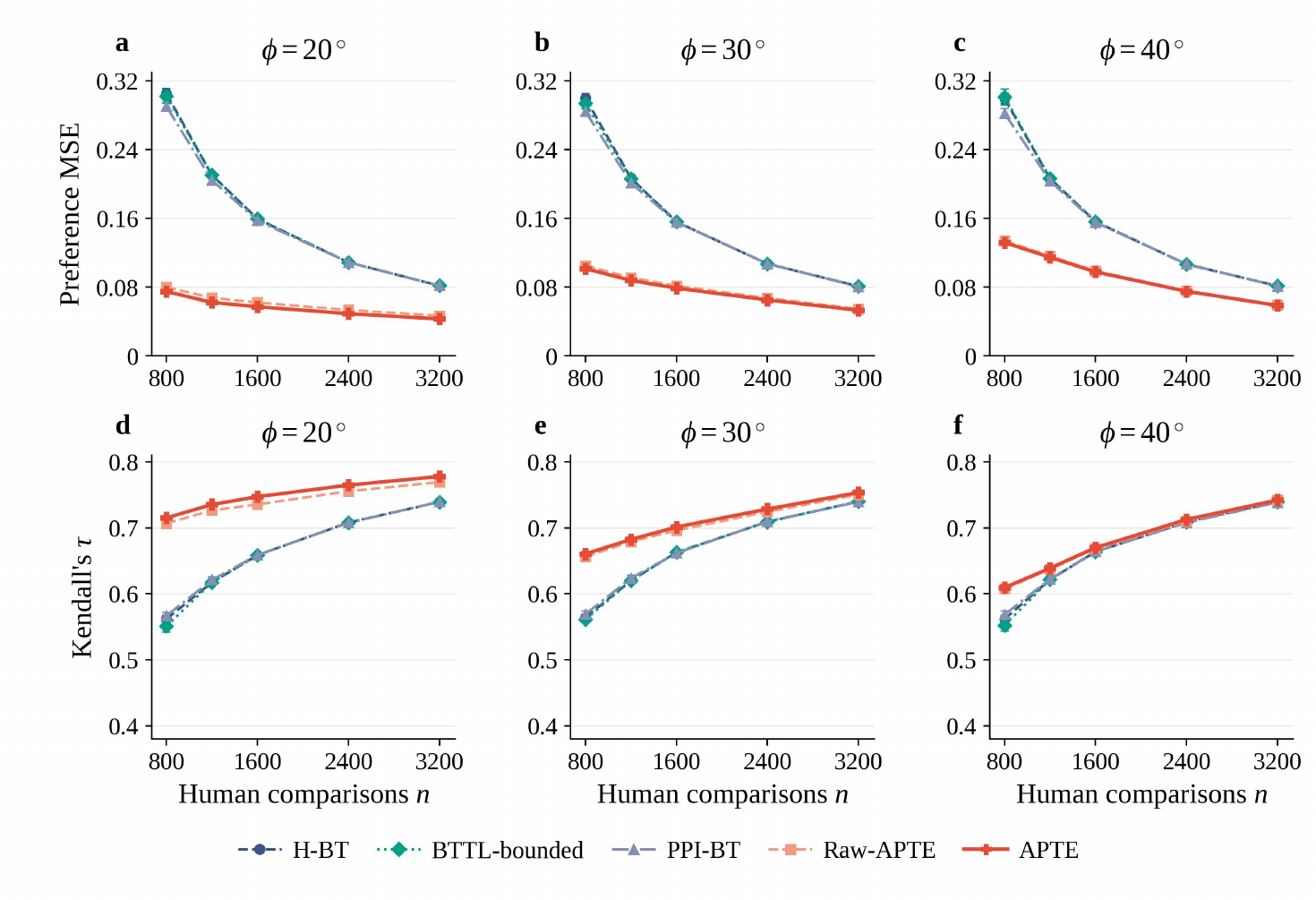}
    \caption{MSE (top) and Kendall's $\tau$ (bottom) as functions of human sample size $n$ under different levels of preference discrepancy $\phi$.
    Error bars represent one Monte Carlo standard error.}
    \label{fig:overall}
\end{figure}

We first investigate the effect of human sample size on the estimation of human preferences. We vary
$n\in\{800,1200,1600,2400,3200\}$ and consider three levels of preference discrepancy, $\phi\in\{20^\circ,30^\circ,40^\circ\}$, while fixing $N=320000$. Figure~\ref{fig:overall} reports the average MSE and Kendall's $\tau_b$.

APTE achieves the lowest MSE in all 15 settings and
the highest Kendall's $\tau_b$ in 14 of them.
Its improvement over H-BT is particularly pronounced
when the human sample size is small and the preference
discrepancy is moderate. For example, when $\phi=20^\circ$, APTE with $n=800$ achieves a smaller MSE than H-BT with $n=3200$, illustrating that machine comparisons can substantially reduce the number of human comparisons required for accurate preference estimation. As $\phi$ increases, the advantage of APTE over H-BT becomes smaller due to the increasing preference discrepancy. This is consistent with the risk bound in Theorem~\ref{thm:apte-rate}, which shows that the benefit of transfer depends on both the human sample size and the preference discrepancy. BTTL-bounded and PPI-BT perform similarly to H-BT in most settings, suggesting that learning a common preference space can be more effective than transferring preferences from individual machine judges or using their average predictions.

\subsection{Effect of preference discrepancy}

We next investigate the ability of APTE to adapt to
different levels of preference discrepancy. We vary
$\phi\in\{0^\circ,15^\circ,30^\circ,45^\circ,60^\circ,
75^\circ,90^\circ\}$ and consider three human sample
sizes $n\in\{400,800,1600\}$. All other parameters
remain unchanged.

\begin{figure}[t]
    \centering
    \includegraphics[width=\linewidth]{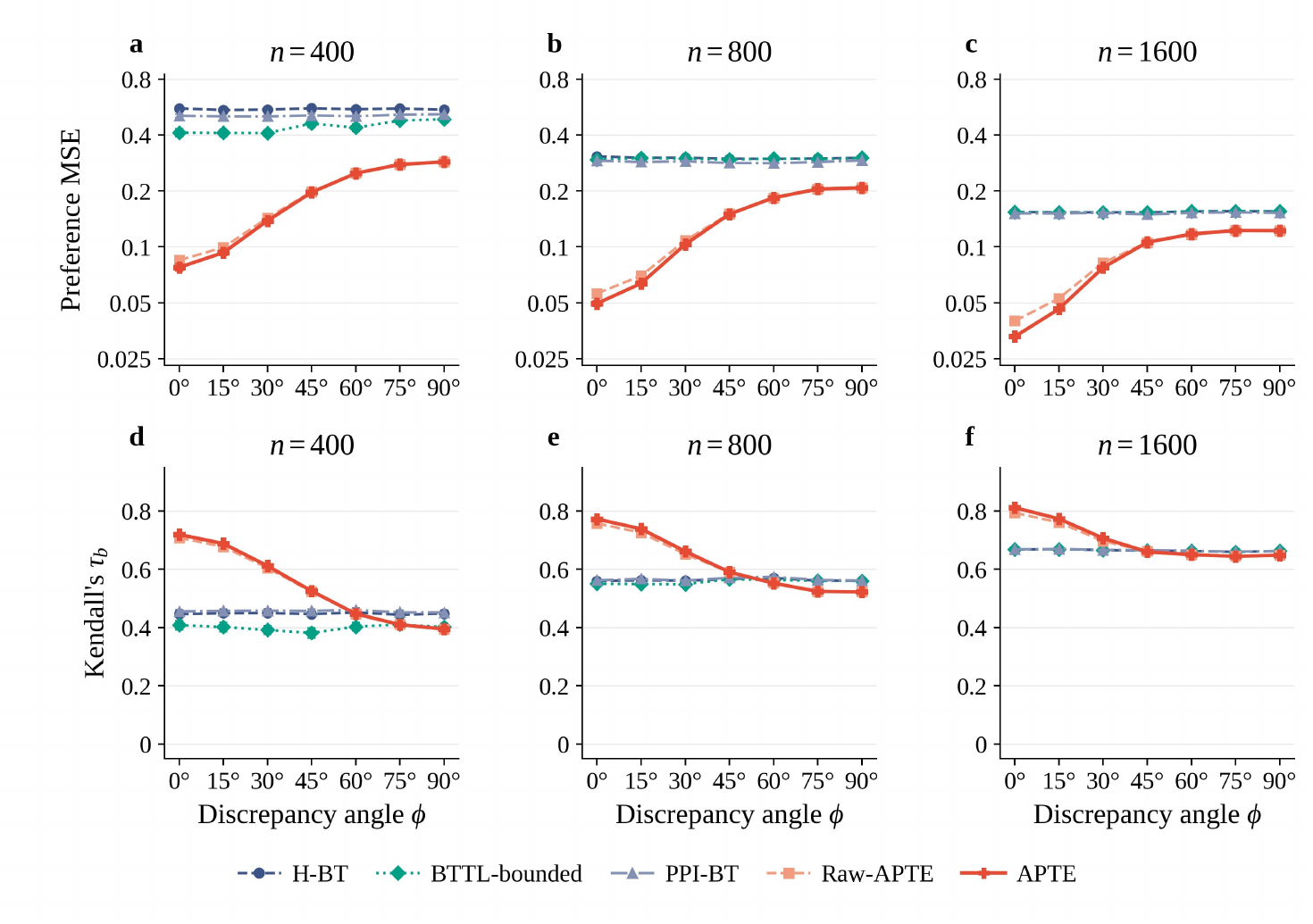}
    \caption{MSE (top) and Kendall's $\tau$ (bottom)
    under different levels of preference discrepancy
    $\phi$ and human sample sizes $n$.}
    \label{fig:discrepancy}
\end{figure}

Figure~\ref{fig:discrepancy} shows that APTE achieves
substantial improvements over H-BT when $\phi$ is small, as the machine preference space provides a good
approximation to human preferences. As $\phi$ increases, the benefit of using machine comparisons diminishes. Nevertheless, APTE achieves a lower MSE than H-BT in all settings, even when $\phi=90^\circ$, where human preferences are orthogonal to the population machine preference space.

\begin{figure}[t]
    \centering
    \includegraphics[width=0.9\linewidth]{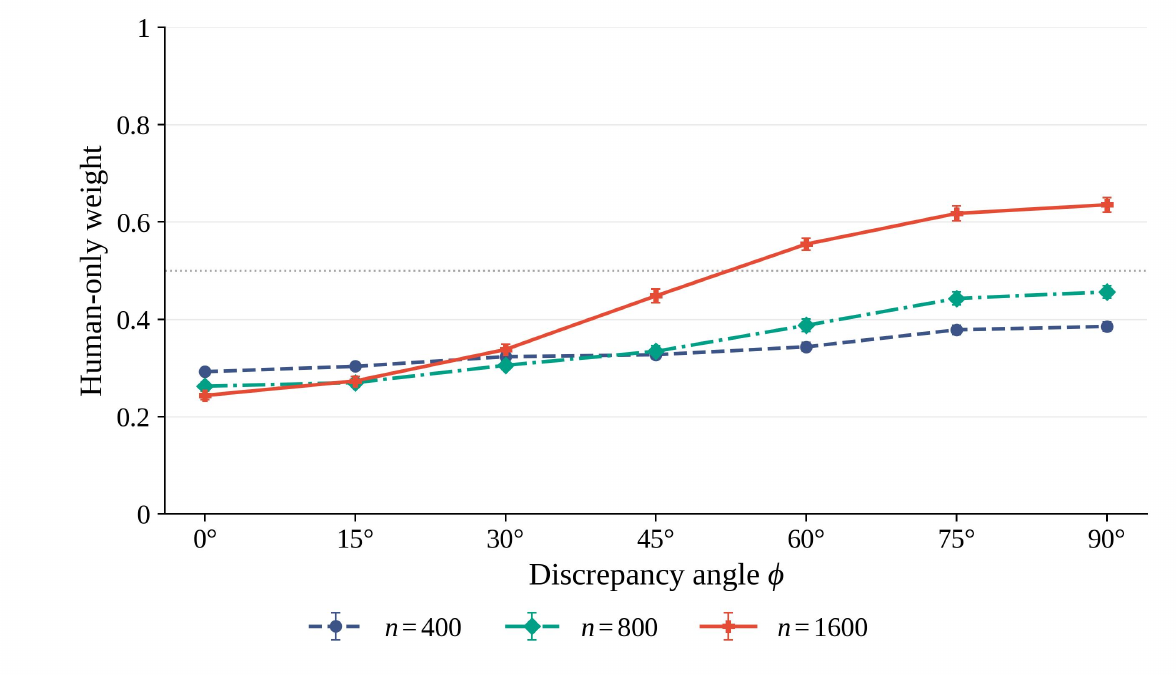}
    \caption{Average weight assigned to the human-only
    estimator in APTE as a function of $\phi$ for
    different human sample sizes.}
    \label{fig:adaptive-weight}
\end{figure}

To understand this adaptive behaviour,
Figure~\ref{fig:adaptive-weight} shows the average
weight assigned to the human-only estimator in APTE.
As $\phi$ increases, APTE assigns more weight to the
human-only estimator, and this change is more
pronounced for larger $n$. For example, when $n=1600$,
the weight increases from $0.24$ to $0.64$ as $\phi$
increases from $0^\circ$ to $90^\circ$.
This is because more human comparisons allow APTE
to better distinguish the relative performance of
the human-only and transferred estimators.
These results illustrate how APTE adapts to preference
discrepancy without prior knowledge of $\epsilon^2$,
as suggested by Theorem~\ref{thm:apte-rate}.

\subsection{Effect of machine judge heterogeneity}

We also study the effect of heterogeneity among machine judges. We keep the construction of $V$ unchanged and set
$
    U_{r\cdot}
    =\frac{1}{\sqrt M}
    \left(\sqrt{2}\cos\frac{2\pi r}{M},
          \sqrt{2}\sin\frac{2\pi r}{M},1\right),
    \ r=1,\ldots,M,
$
and
$
    D=0.65M\,\mathrm{diag}
    \left(
        \sqrt{\frac{\gamma}{2(1-\gamma)}},
        \sqrt{\frac{\gamma}{2(1-\gamma)}},
        1
    \right).
$
Let $\bar s_0=M^{-1}\sum_{r=1}^M s_{0r}$ denote the
average machine preference vector. Under this construction,
\[
    \gamma=
    \frac{\sum_{r=1}^M\|s_{0r}-\bar s_0\|_2^2}
         {\sum_{r=1}^M\|s_{0r}\|_2^2},
\]
so that a larger $\gamma$ corresponds to greater
heterogeneity among machine judges. We set
$\theta_0=0.65\sqrt{M}v_3=\bar s_0$, which gives
$\epsilon^2=0$ and $\omega_0=1$ for all values of $\gamma$. This allows us to examine the effect of machine judge heterogeneity while keeping the preference discrepancy and directional signal strength fixed. We consider $\gamma\in\{0.2,0.6,0.8\}$ and fix $n=800$.

\begin{figure}[t]
    \centering
    \includegraphics[width=\linewidth]
    {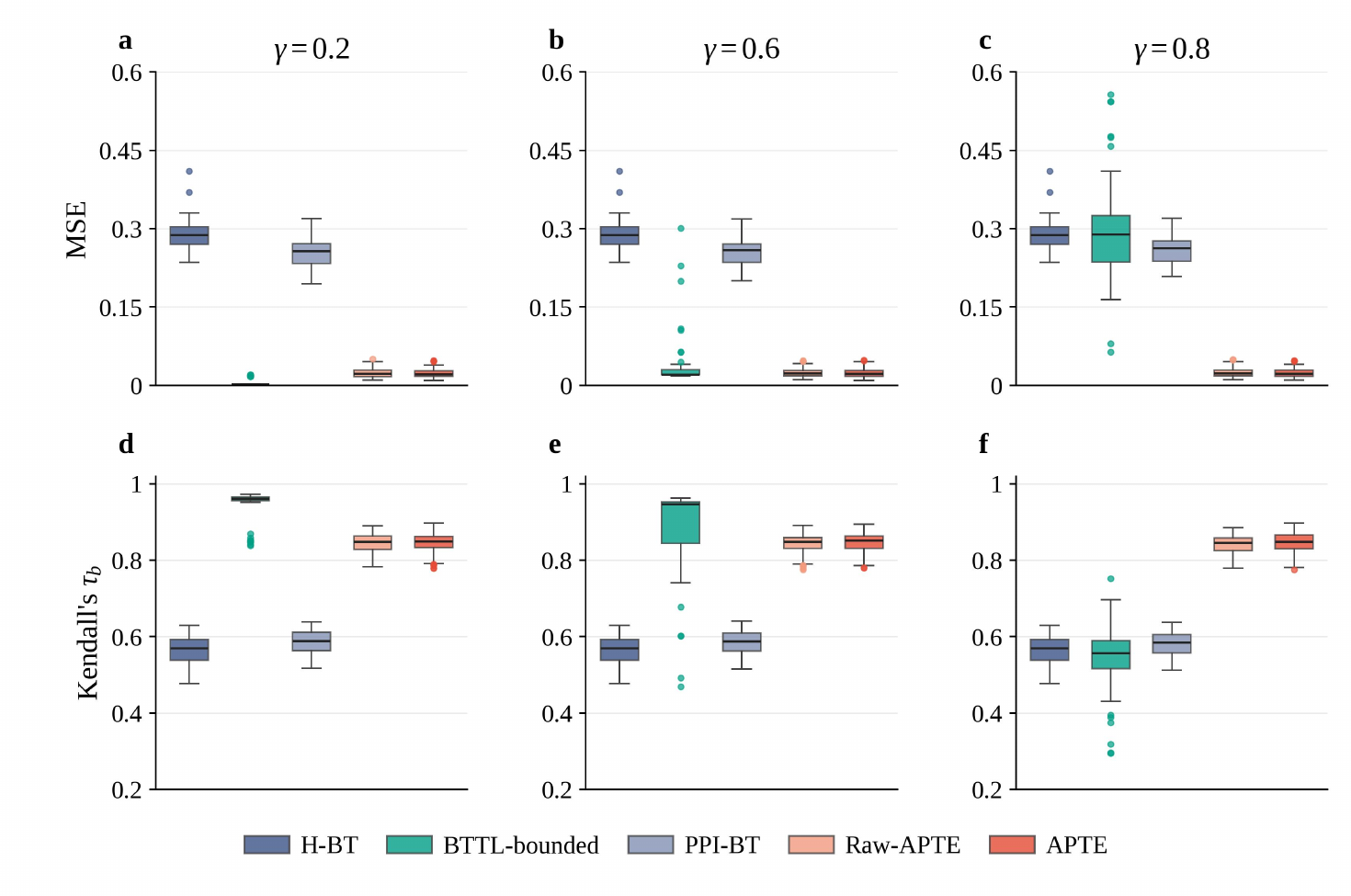}
    \caption{Boxplots of MSE (top) and Kendall's $\tau$
    (bottom) under different levels of machine judge
    heterogeneity $\gamma$.}
    \label{fig:heterogeneity}
\end{figure}

Figure~\ref{fig:heterogeneity} shows that BTTL-bounded
performs best when $\gamma=0.2$, but its performance
deteriorates as $\gamma$ increases. In contrast, both
the MSE and Kendall's $\tau_b$ of APTE remain nearly
unchanged. When $\gamma=0.8$, APTE clearly outperforms
BTTL-bounded. This is consistent with the risk bound
in Theorem~\ref{thm:apte-rate}, in which the benefit of transfer is governed by the preference discrepancy
$\epsilon^2$ and the directional signal strength $\omega_0$, rather than machine judge heterogeneity itself. By learning a common preference space, APTE can benefit from machine comparisons even when individual machine judges have substantially different preferences.

\subsection{Effect of directional signal strength}

We next investigate how machine signal strength along the human preference direction affects the performance of APTE. We set $\phi=0$ and let the human preference scores lie along one of the three singular vectors $v_j$, $j\in\{1,2,3\}$. Thus,
\[
    \theta_0=0.65\sqrt M\,v_j,
    \qquad
    \omega_0=\frac{0.65^2M^2}{\sigma_j^2}.
\]
Since $\sigma_1:\sigma_2:\sigma_3=1:0.8:0.2$,
the corresponding values of $\omega_0$ are in the ratio $1:1.56:25$. This allows us to vary the directional signal strength while keeping $\epsilon^2=0$. We fix $n=800$ and vary
$N\in\{80000,160000,320000,640000\}$.

\begin{figure}[t]
    \centering
    \includegraphics[width=\linewidth]
    {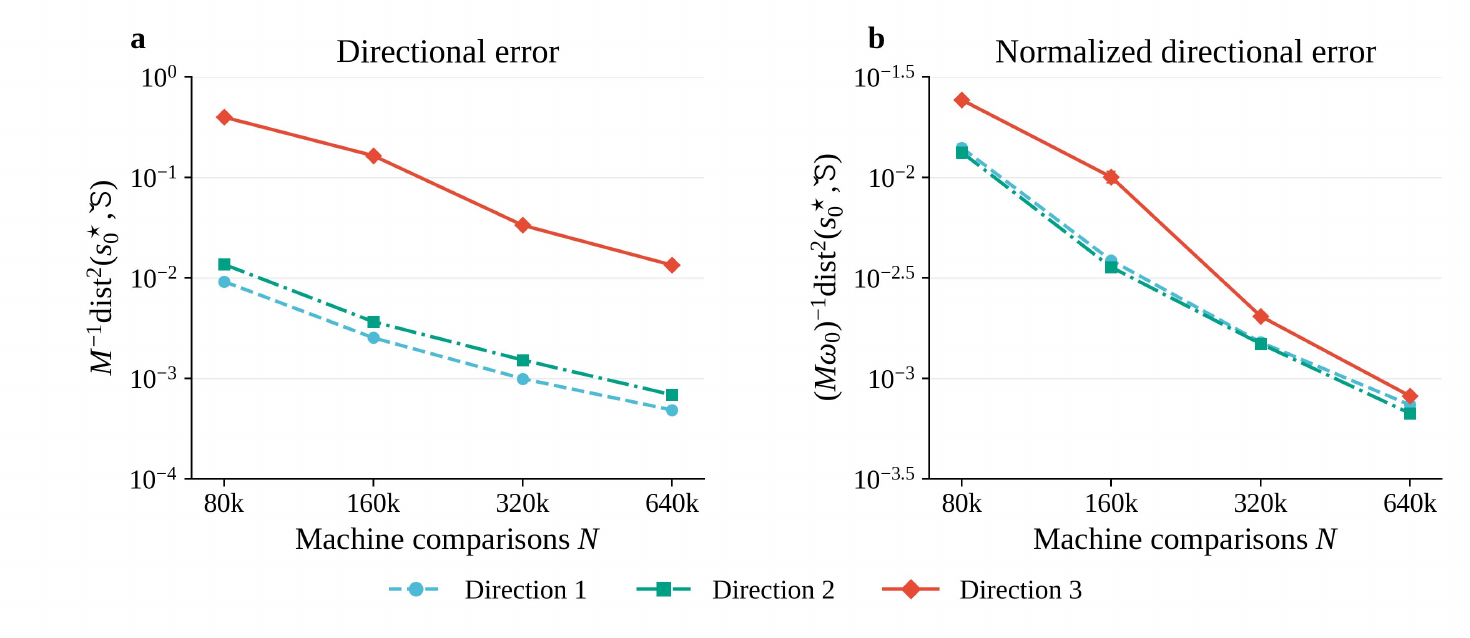}
    \caption{Directional approximation error (left)
    and its normalized version (right) as functions
    of the machine sample size $N$.}
    \label{fig:directional-error}
\end{figure}

\begin{figure}[t]
    \centering
    \includegraphics[width=\linewidth]
    {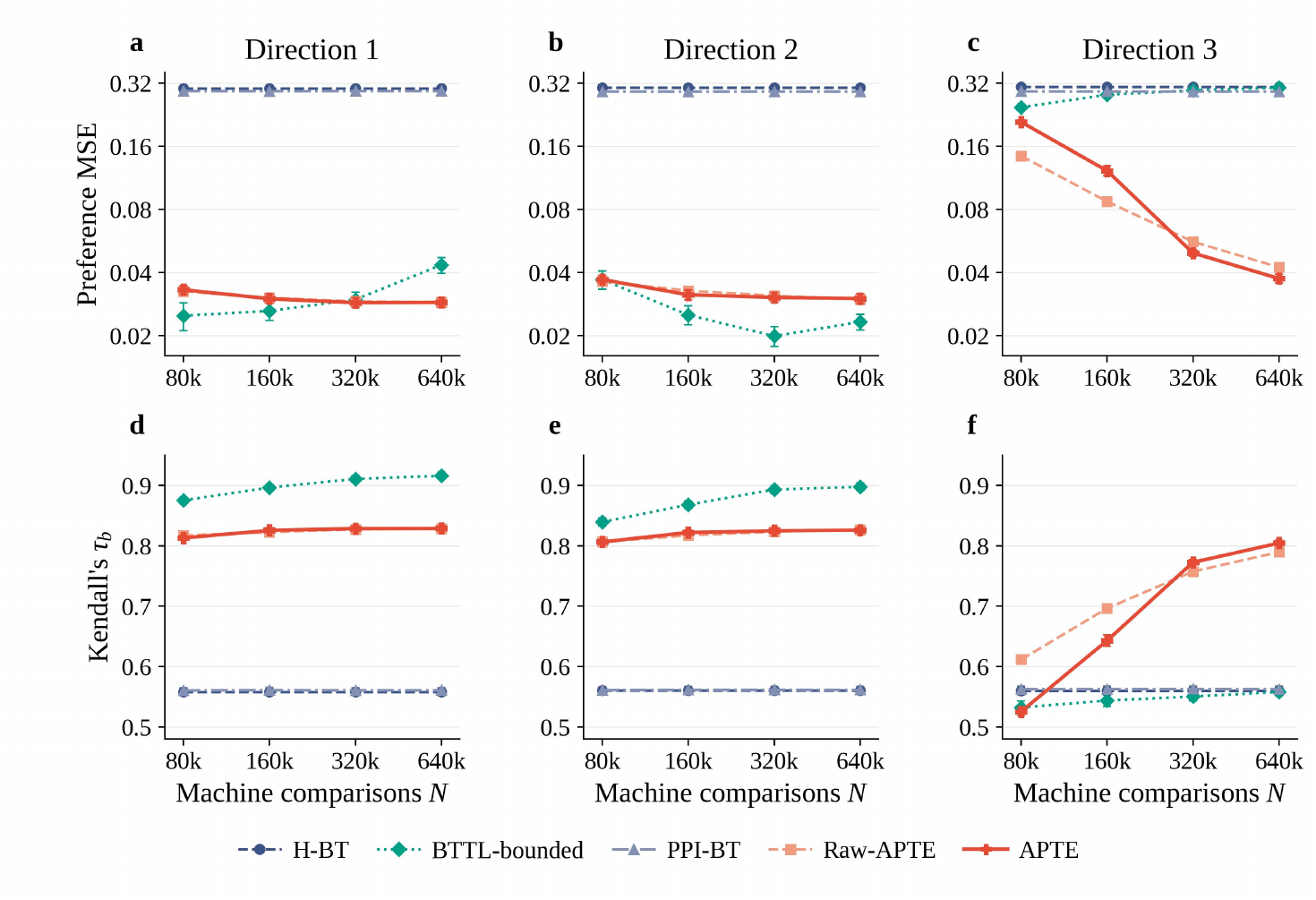}
    \caption{MSE (top) and Kendall's $\tau$ (bottom)
    as functions of the machine sample size $N$
    for different human preference directions.}
    \label{fig:directional-performance}
\end{figure}

Figure~\ref{fig:directional-error} shows the directional approximation error
$M^{-1}\mathrm{dist}^2(\theta_0,\check{\mathcal S})$
and its normalized version $(M\omega_0)^{-1}\mathrm{dist}^2
(\theta_0,\check{\mathcal S})$.
The approximation error decreases with $N$ and is larger for directions associated with smaller singular values. After dividing by $\omega_0$, the three curves become much closer, especially for large $N$. This is consistent with the directional error bound in Theorem~\ref{thm:directional}.
These results suggest that the benefit of machine
comparisons depends not only on their sample size,
but also on their signal strength along the human
preference direction.

Figure~\ref{fig:directional-performance} shows how
the directional approximation error affects human
preference estimation. For the first two directions,
APTE performs well even when $N$ is relatively small,
and increasing $N$ brings little further improvement.
For the third direction, both estimation and ranking
accuracy improve substantially as $N$ increases.
These results are consistent with the term
$\omega_0 M/N$ in Theorem~\ref{thm:apte-rate}:
more machine comparisons are needed to achieve the
same estimation accuracy when the machine signal
along the human preference direction is weak.

\subsection{Benefit of Fisher correction}

We finally study the benefit of Fisher correction by
comparing APTE with Raw-APTE. Both methods use the same human and machine comparisons and differ only in the construction of the machine preference space.
In this experiment, we consider a random low-rank
structure for $S_0$. We generate two independent
$M\times 3$ matrices with independent $\mathrm{Unif}(-1,1)$ entries and obtain $U$ and $V$ by thin QR decomposition, where the second matrix is column-centred before decomposition. We set
$
    D=\kappa M\,\mathrm{diag}(1,0.6,0.3),
$
where $\kappa$ is chosen such that
$\max_{r\in[M]}\Delta(s_{0r})=4$.
The human preference scores are generated as
\[
    \theta_0=a_H\sqrt M
    \left\{
        \frac{\cos\phi}{\sqrt{3}}(v_1+v_2+v_3)
        +\sin\phi\,v_\perp
    \right\},
\]
where $v_\perp$ is obtained by projecting a standard
Gaussian vector onto
$\mathcal S_0^\perp\cap\mathbf{1}^\perp$ and normalizing
it to have unit norm. We choose $a_H$ to ensure that $\Delta(\theta_0)\leq 2.5$ for both values of $\phi$, whose specific value is given in the Supplementary Material. 

We consider $M\in\{50,100\}$, $n=8M$,
$N\in\{64M^2,256M^2\}$ and
$\phi\in\{0^\circ,10^\circ\}$.
In addition to MSE and Kendall's $\tau$, we report
the directional approximation error (DE) $\mathrm{DE}(\widehat{\mathcal S})
    =\frac{1}{M}
    \mathrm{dist}^2(s_0^\star,\widehat{\mathcal S}),
$
where $\widehat{\mathcal S}$ denotes the machine
preference space estimated by each method.

\begin{table}[htbp]
\centering
\caption{Equal-budget comparison of Raw-APTE and APTE over 50 replications. Directional error (DE) and MSE are multiplied by $10^3$. Parentheses contain Monte Carlo standard errors. Bold indicates the better mean within each pair.}
\label{tab:fisher-correction}
\small
\setlength{\tabcolsep}{1.6pt}
\renewcommand{\arraystretch}{1.1}
\begin{tabular*}{\linewidth}{@{\extracolsep{\fill}}rrr rr rr rr@{}}
\toprule
 & & & \multicolumn{2}{c}{DE $\downarrow$} & \multicolumn{2}{c}{MSE $\downarrow$} & \multicolumn{2}{c}{Kendall $\tau\uparrow$}\\
\cmidrule(lr){4-5}\cmidrule(lr){6-7}\cmidrule(lr){8-9}
$M$ & $N/M^2$ & $\phi$ & Raw & APTE & Raw & APTE & Raw & APTE \\
\midrule
50 & 64 & $0^{\circ}$ & 12.85 (0.42) & \textbf{8.57} (0.30) & 53.03 (1.89) & \textbf{50.99} (1.98) & 0.7553 (0.0049) & \textbf{0.7637} (0.0052) \\
50 & 64 & $10^{\circ}$ & 12.47 (0.41) & \textbf{8.32} (0.29) & 58.28 (2.07) & \textbf{56.28} (2.09) & 0.7401 (0.0049) & \textbf{0.7480} (0.0052) \\
50 & 256 & $0^{\circ}$ & 3.37 (0.16) & \textbf{1.64} (0.07) & 49.45 (2.11) & \textbf{49.12} (2.12) & 0.7668 (0.0053) & \textbf{0.7675} (0.0055) \\
50 & 256 & $10^{\circ}$ & 3.27 (0.15) & \textbf{1.60} (0.07) & 54.52 (2.12) & \textbf{54.14} (2.10) & 0.7516 (0.0055) & \textbf{0.7541} (0.0053) \\
\midrule
100 & 64 & $0^{\circ}$ & 6.93 (0.19) & \textbf{4.03} (0.11) & 30.30 (1.76) & \textbf{28.07} (1.76) & 0.8073 (0.0051) & \textbf{0.8167} (0.0052) \\
100 & 64 & $10^{\circ}$ & 6.72 (0.18) & \textbf{3.90} (0.10) & 36.11 (2.08) & \textbf{33.97} (2.02) & 0.7842 (0.0047) & \textbf{0.7918} (0.0046) \\
100 & 256 & $0^{\circ}$ & 1.64 (0.05) & \textbf{0.85} (0.02) & 26.58 (1.79) & \textbf{25.91} (1.79) & 0.8241 (0.0055) & \textbf{0.8268} (0.0055) \\
100 & 256 & $10^{\circ}$ & 1.59 (0.05) & \textbf{0.82} (0.02) & 32.45 (2.06) & \textbf{31.94} (2.06) & 0.7977 (0.0049) & \textbf{0.7994} (0.0049) \\
\bottomrule
\end{tabular*}
\end{table}

Table~\ref{tab:fisher-correction} shows that APTE
achieves smaller directional approximation errors
and MSEs, as well as higher Kendall's $\tau$ values,
than Raw-APTE in all the reported settings.
In particular, when $N/M^2=256$, Fisher correction
reduces the directional approximation error by
approximately 50\%. These results illustrate the benefit of Fisher correction when sufficiently many machine comparisons are available.

\section{Application to LLM Ranking}

We apply APTE to human and machine preference data
from Preference Proxy Evaluations (PPE)
\citep{frick2025evaluate}. The human preference data,
Human Preference V1,\footnote{\url{https://huggingface.co/datasets/lmarena-ai/PPE-Human-Preference-V1}}
contain 16,038 pairwise comparisons of responses
generated by 20 candidate LLMs, including GPT-4o,
Claude-3-Opus, Gemini-1.5-Pro and Llama-3-70B,
with human preference labels collected from Chatbot Arena. The machine preference data are obtained from the corresponding evaluation results of LLM judges and
reward models released by the authors.\footnote{\url{https://huggingface.co/datasets/lmarena-ai/ppe-result-data}}

To construct a balanced machine comparison design,
we select 17 candidate LLMs and 17 machine judges
such that each judge has sufficient comparison records
for every candidate pair. The machine judges include
nine LLM judge configurations, such as GPT-4o under
AlpacaEval and Claude-3.5-Sonnet under ArenaHard,
and eight reward models, such as Athene-RM-70B and
InternLM2-20B-Reward. Unlike LLM judges, which directly compare two responses, reward models assign a score to each response. For reward models, we therefore treat the response with the higher score as the preferred one. We exclude comparisons without a
clear winner from both the human and machine datasets.

\begin{figure}[t]
    \centering
    \includegraphics[width=\linewidth]{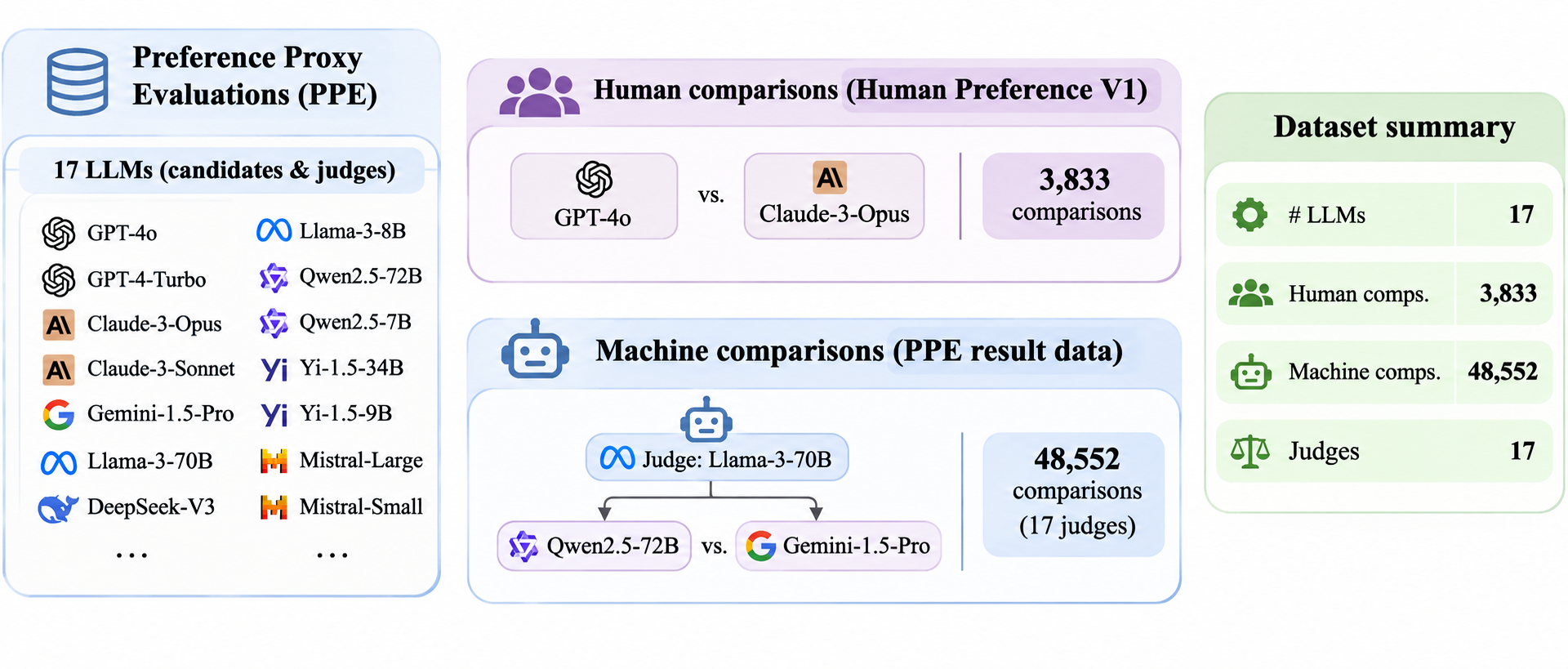}
    \caption{Illustration of the human and machine comparison
    data from PPE, with representative candidate LLMs
    and machine judges.}
    \label{fig:ppe-overview}
\end{figure}

For each machine judge $r\in[M]$ and candidate pair $i<k$,
we randomly sample 21 comparisons without replacement,
using seven for pilot estimation and the remaining
fourteen for Fisher correction. This gives
\[
    M=17,\quad
    N_1=7M\binom{M}{2}=16184,\quad
    N_2=14M\binom{M}{2}=32368,\quad
    N=N_1+N_2=48552.
\]
By construction, for $l=1,2$,
\[
    \frac{1}{N_l}\sum_{j\in\mathcal I_{M,l}}
    \mathbf{1}\{R_j=r,I_j^M=i,K_j^M=k\}
    =\frac{2}{M^2(M-1)},
\]
for all $r\in[M]$ and $i<k$, yielding a balanced machine
comparison design. We also obtain 3833 human comparisons
after excluding comparisons without a clear winner.
The human and machine datasets have no common questions. Figure~\ref{fig:ppe-overview} illustrates the structure of the human and machine comparison data used in our analysis, with representative candidate LLMs and machine judges.

\begin{figure}
    \centering
    \includegraphics[width=\linewidth]{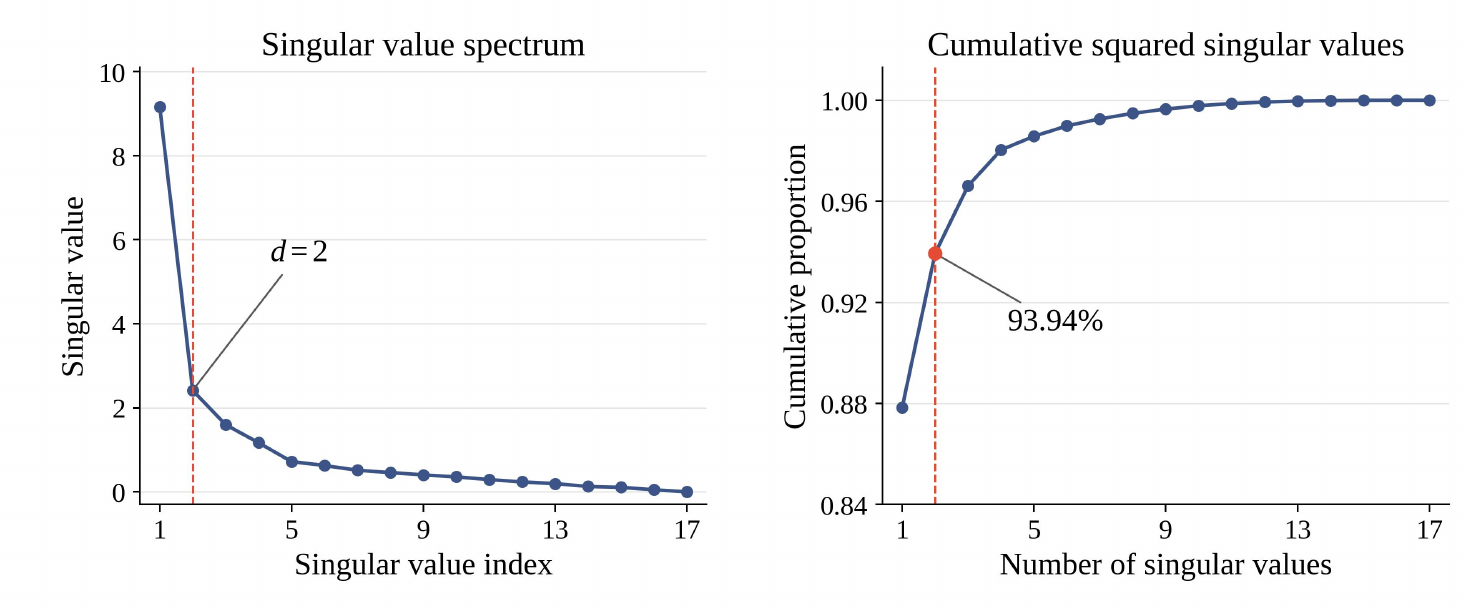}
    \caption{Singular values (left) and cumulative proportion of squared singular values (right) of the estimated machine preference matrix.}
    \label{fig:ppe-spectrum}
\end{figure}

\begin{figure}
    \centering
    \includegraphics[width=0.85\linewidth]
    {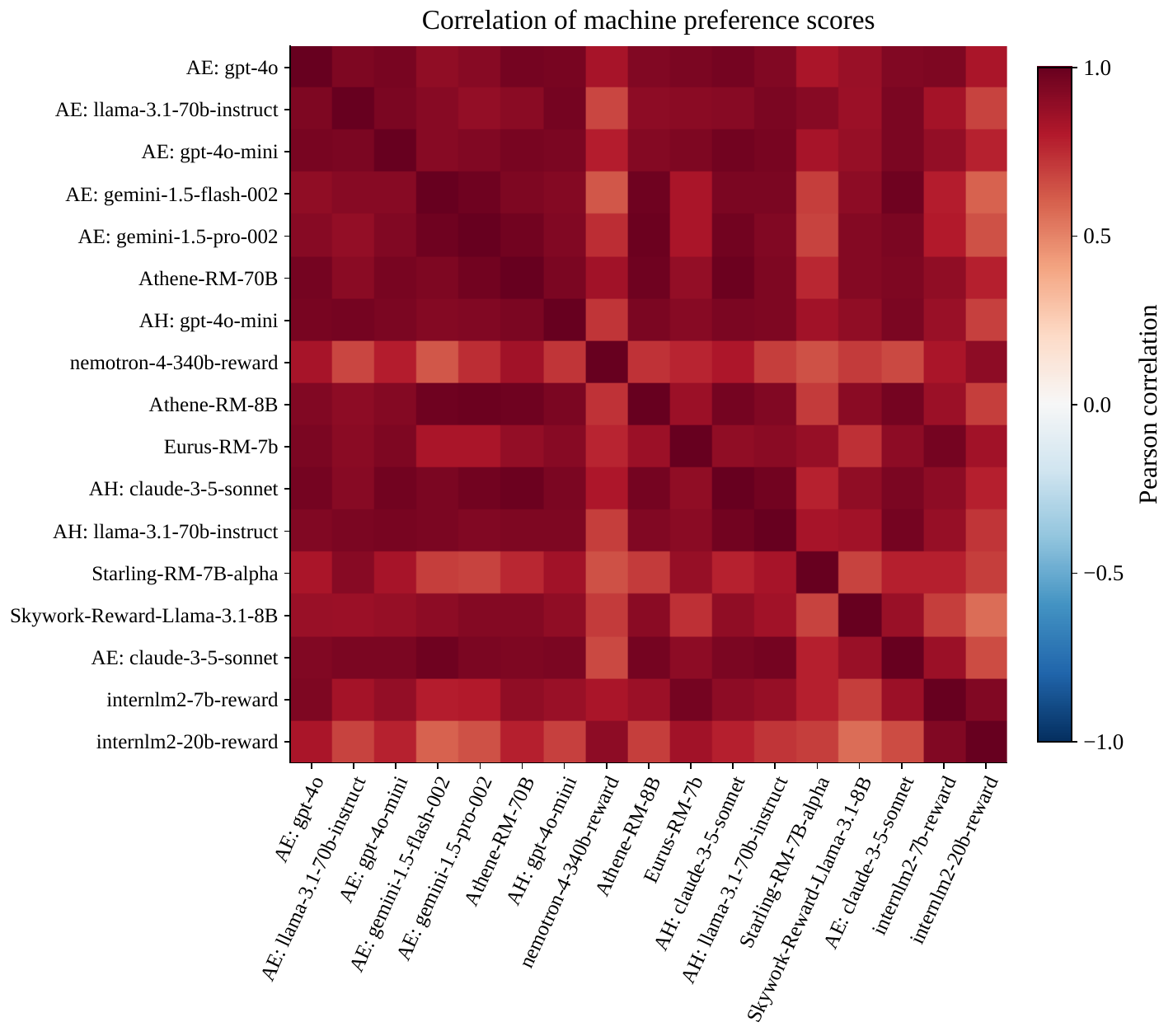}
    \caption{Pairwise Pearson correlations between the
    estimated preference scores of the 17 machine judges. AE and AH denote the AlpacaEval and Arena-Hard
evaluation protocols, respectively.}
    \label{fig:ppe-correlation}
\end{figure}

To examine the low-rank structure of machine preferences, we fit a separate Bradley--Terry model for each machine judge and compute the singular values of the resulting score matrix. As shown in Figure~\ref{fig:ppe-spectrum}, the first two singular values account for $93.94\%$ of the squared Frobenius norm of the estimated matrix, suggesting an approximately low-rank structure. We select $d=2$ by three-fold cross-validation on $\mathcal D_{M,1}$.
Figure~\ref{fig:ppe-correlation} shows the pairwise
Pearson correlations between the estimated preference
score vectors of the 17 machine judges. The correlations range from $0.557$ to $0.980$, with an average of $0.857$. Together, these results suggest that machine judges share a low-dimensional preference structure despite their individual differences.

We first evaluate the performance of APTE in predicting human preferences and compare it with the same methods as in the simulation studies. In each of 50 replications, we randomly divide the 3833 human comparisons into 3000 training comparisons and 833 test comparisons. We then randomly sample
$n\in\{200,400,800,1600,3000\}$ comparisons without
replacement from the training set, keeping the test
set fixed across different values of $n$.
All methods are evaluated using the same training and
test samples. We report the average logistic loss and
prediction accuracy on the test data over 50 replications. Details of parameter settings, tuning and evaluation are provided in the Supplementary Material. 

Figure~\ref{fig:ppe-performance} shows that APTE achieves the lowest average logistic loss among the methods shown for all five human sample sizes. The improvement over H-BT is particularly pronounced when $n$ is small, and the differences between the methods become smaller as $n$ increases. Compared with Raw-APTE, APTE achieves a lower logistic loss across all sample sizes, while their prediction accuracies are similar, with Raw-APTE performing slightly better.  Overall, these results demonstrate the benefit of using machine comparisons for human preference estimation, particularly when human comparisons are limited.

\begin{figure}
    \centering
    \includegraphics[width=\linewidth]{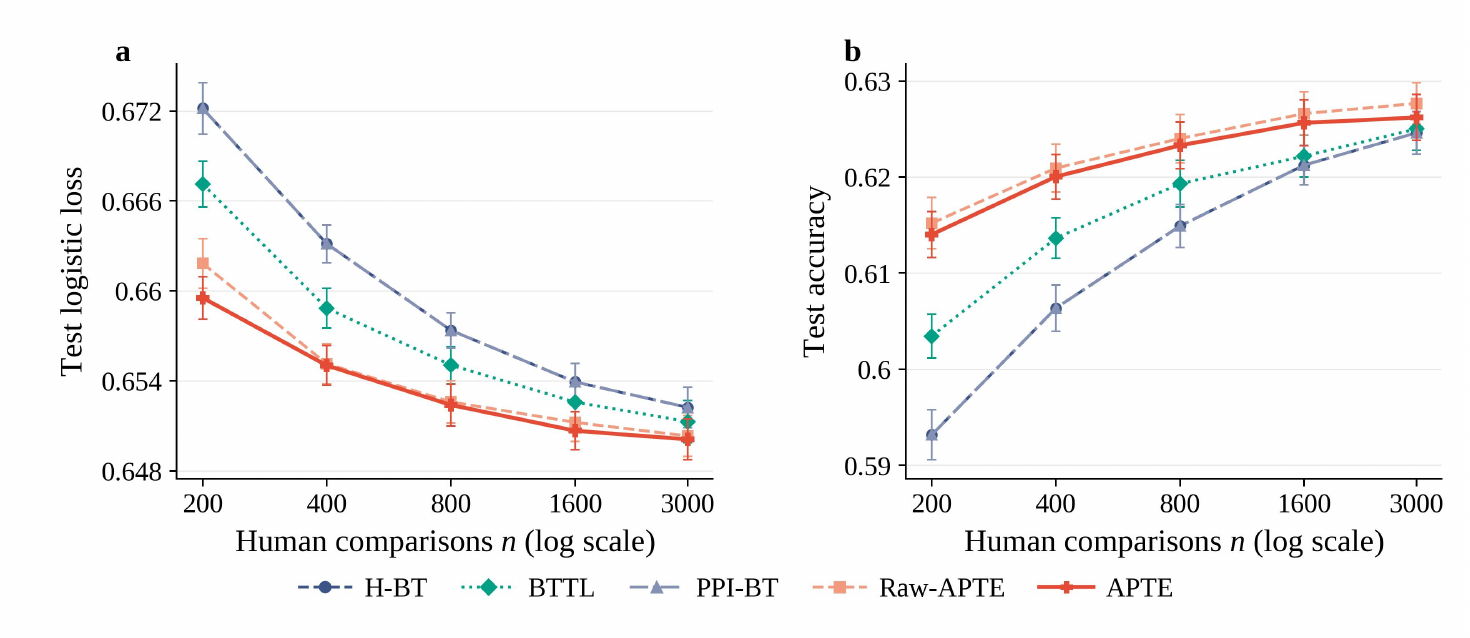}
    \caption{Test logistic loss (left) and test accuracy
    (right) on the PPE dataset as functions of the human
    sample size $n$.}
    \label{fig:ppe-performance}
\end{figure}

\begin{figure}
    \centering
    \includegraphics[width=\linewidth]{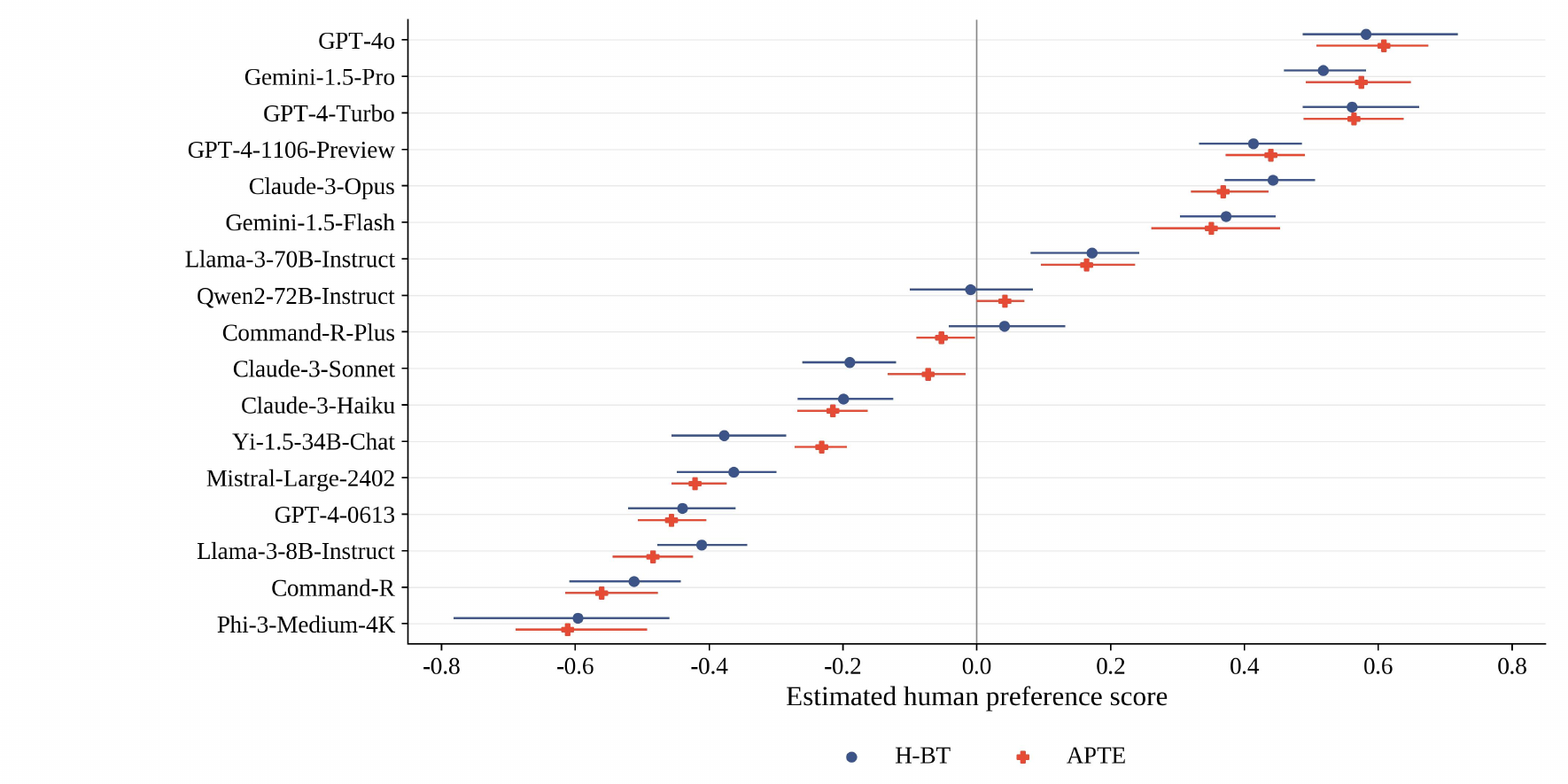}
    \caption{Estimated human preference scores of the
    17 candidate LLMs using APTE and H-BT with $n=3000$.
    Points represent average scores, and horizontal
    bars indicate the 5th and 95th percentiles over
    50 replications.}
    \label{fig:ppe-ranking}
\end{figure}

We next use APTE to estimate the human preference scores of the 17 candidate LLMs and compare the results with those of H-BT. We set $n=3000$ and rank the candidate LLMs according to their average estimated scores over 50 replications. Figure~\ref{fig:ppe-ranking} shows the
average estimated scores, together with their 5th and
95th percentiles across replications.
GPT-4o, Gemini-1.5-Pro and GPT-4-Turbo have the highest average preference scores under APTE and are ranked among the top three in all 50 replications.
While APTE and H-BT produce similar rankings for the
top models, they differ in the relative rankings of
several other models, such as Claude-3-Sonnet and
Yi-1.5-34B-Chat. These differences illustrate how
incorporating machine comparisons can affect the
estimated human preferences and the resulting LLM rankings.

We further examine the stability of the estimated
preference scores and rankings across the 50 replications. As shown in Table~\ref{tab:ppe-stability}, APTE produces more consistent rankings than H-BT and reduces the average standard deviation of ranks and preference scores by $32.7\%$ and $28.6\%$, respectively. Together with the prediction results, these findings suggest that incorporating machine comparisons can improve both the predictive performance and stability of human preference estimation.

\begin{table}
    \centering
    \caption{Stability of estimated human preference scores
    and rankings on the PPE dataset over 50 replications
    with $n=3000$. SD denotes standard deviation.
    Bold indicates the better value.}
    \label{tab:ppe-stability}
    \begin{tabular}{lcc}
        \toprule
        Stability measure & H-BT & APTE \\
        \midrule
        Average pairwise Kendall's $\tau_b$ $\uparrow$
            & 0.9170 & \textbf{0.9497} \\
        Average rank SD $\downarrow$
            & 0.6605 & \textbf{0.4447} \\
        Average score SD $\downarrow$
            & 0.0546 & \textbf{0.0390} \\
        Average 90\% quantile interval width $\downarrow$
            & 0.1688 & \textbf{0.1259} \\
        \bottomrule
    \end{tabular}
\end{table}

\bibliography{bibliography.bib}

\end{document}